\documentclass[10pt,twocolumn,letterpaper]{article}

\usepackage[pagenumbers]{cvpr}   %

\usepackage{amssymb, amsmath, amsthm, mathtools, siunitx}
\usepackage{tcolorbox}
\usepackage{tabularx}
\usepackage{colortbl}
\usepackage{soul}   %

\makeatletter
\AddToHook{cmd/appendix/before}{%
  \crefalias{chapter}{appendix}%
  \crefalias{section}{appendix}%
  \crefalias{subsection}{appendix}%
  \crefalias{subsubsection}{appendix}%
}
\makeatother

\newcommand{\mypara}[1]{\vspace{2pt}\noindent\textbf{#1}}
\usepackage{xcolor}
\definecolor{flopgain}{RGB}{0,128,64}
\definecolor{floploss}{RGB}{190,30,45}
\newcommand{\gain}[1]{\,\textcolor{flopgain}{\scriptsize$\downarrow$#1$\times$}}
\newcommand{\loss}[1]{\,\textcolor{floploss}{\scriptsize$\uparrow$#1$\times$}}

\newcolumntype{Y}{>{\centering\arraybackslash}X}
\tcbset{
  boxsep=3pt,   %
  left=2pt,     %
  right=2pt,    %
  top=2pt,      %
  bottom=2pt    %
}
\newtheorem{insight}{Finding}
\newenvironment{tcolorboxinsight}[1][]{%
    \begin{tcolorbox}[#1]
    \begin{insight}
}{%
    \end{insight}
    \end{tcolorbox}
}

\definecolor{hlbluebase}{RGB}{225,235,245}
\definecolor{hlamberbase}{RGB}{255,191,0}
\definecolor{hllavbase}{RGB}{150,120,210}
\colorlet{hlA}{hlbluebase}     %
\colorlet{hlB}{hlamberbase!20}  %
\colorlet{hlC}{hllavbase!20}

\def\hlrow[#1]{\rowcolor{#1}}

\DeclareRobustCommand{\hltext}[2][hlA]{%
  {\setlength{\fboxsep}{1pt}\colorbox{#1}{\strut #2}}}

\soulregister{\cite}{7}\soulregister{\citep}{7}\soulregister{\cref}{1}\soulregister{\model}{0}

\newcommand{\model}{ATOM\xspace}

\usepackage{microtype}
\usepackage{multirow}

\definecolor{cvprblue}{rgb}{0.21,0.49,0.74}
\usepackage[pagebackref,breaklinks,colorlinks,allcolors=cvprblue]{hyperref}
\usepackage{booktabs}
\usepackage{xcolor}

\def\confName{CVPR}
\def\confYear{2027}

\title{Tokens Where it Matters: Surprise-Driven Adaptive Tokenization for\\ 3D Masked Autoencoding}

\author{
Tommaso Galliena$^{\star}$ \\
Italian Institute of Technology\\
{\tt\small tommaso.galliena@iit.it}
\and
Austin T. Wang$^{\star}$ \\
Simon Fraser University\\
{\tt\small atw7@sfu.ca}
\and
Angel X. Chang\\
Simon Fraser University\\
{\tt\small angelx@sfu.ca}
\end{tabular}\\[1ex]
\begin{tabular}{c}
\small{\url{https://3dlg-hcvc.github.io/atom/}}
}

\begin{document}

\twocolumn[{%
  \renewcommand\twocolumn[1][]{#1}%
  \maketitle
  \begin{center}
  \makeatletter\def\@captype{figure}\makeatother
  \setkeys{Gin}{width=\linewidth}
  \begin{tabularx}{\textwidth}{>{\centering\arraybackslash}m{0.58\textwidth} @{\hspace{1mm}} Y}
    \includegraphics{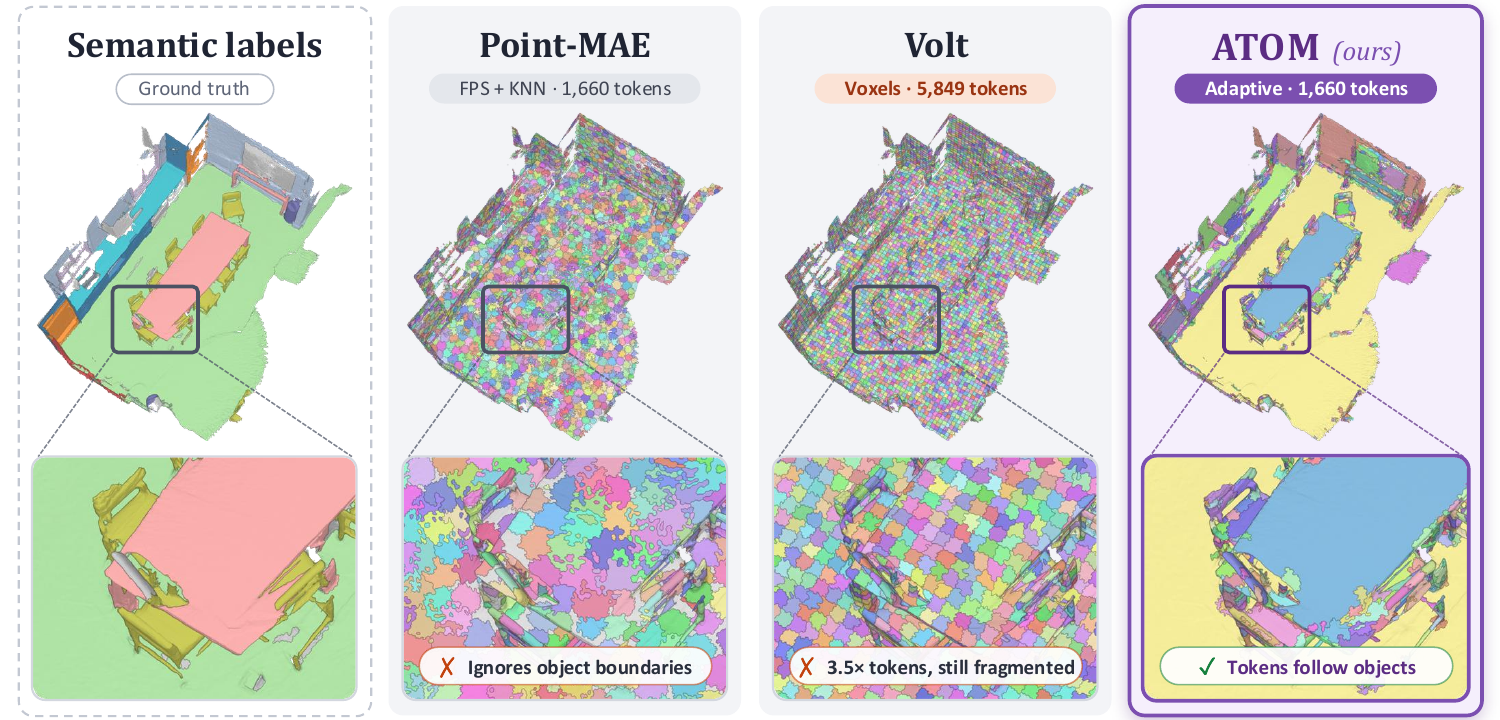} & \includegraphics{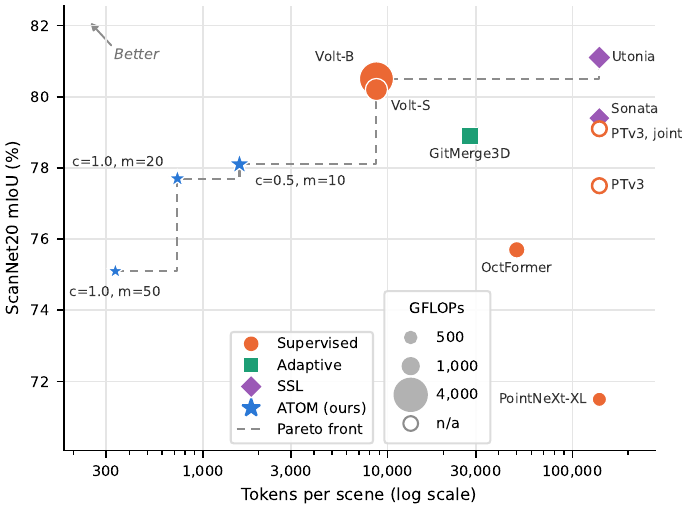}
  \end{tabularx}
  \caption{\textbf{Tokens where it matters.}
  \emph{Left}: Existing encoders tokenize with geometric priors. FPS + kNN
(Point-MAE~\cite{pang2023masked}) and voxels (Volt~\cite{yilmaz2026volt}) split large uniform objects (\eg this table), into many tokens and span across object boundaries. 
\model learns without labels where the scene content changes, so its tokens align with objects and concentrate in detailed regions, with fewer tokens overall. \emph{Right}: \model achieves competitive performance with 5.5$\times$ fewer tokens and 5.7$\times$ fewer GFLOPs than Volt~\citep{yilmaz2026volt}.}
  \label{fig:teaser}
\end{center}

}]

\def\thefootnote{$\star$}\footnotetext{Equal contribution}\def\thefootnote{\arabic{footnote}}

\begin{abstract}
Most 3D point cloud encoders split a point cloud into tokens with fixed geometric priors, such as voxel grids or farthest point sampling, so the number of tokens in a region depends on its size rather than the complexity of its content. 
In this work, we study how the choice of tokens affects self-supervised learning of 3D scene representations. 
We propose ATOM (\textbf{A}daptive \textbf{TO}kens for \textbf{M}asked autoencoders), which learns tokens that adapt to the scene content without labels. 
A lightweight model learns to predict masked points from their surroundings, and token boundaries are placed where its predictions change, so large uniform surfaces are partitioned into few tokens while detailed regions are split into many. 
We train a masked autoencoder using independent voxel masking to prevent masked tokens from leaking positional information. 
We achieve competitive performance on segmentation, visual grounding, and question answering, matching or outperforming other MAE and adaptive tokenization methods while requiring fewer GFLOPs and tokens than existing methods. At its most accurate setting, ATOM uses 5.5$\times$ fewer tokens and 5.7$\times$ fewer GFLOPs than Volt-B on ScanNet. 
3D encoders can thus use far fewer tokens when the tokens follow the scene content.
\end{abstract}
    
\section{Introduction}
\label{sec:intro}

Learning general representations for 3D scenes is central to applications such as robotics, augmented reality, and autonomous navigation.
Scenes are commonly represented as point clouds and encoded with transformers~\cite{wu2024point, pang2023masked, yilmaz2026volt, wang2023octformer}. 
These models first partition the input point cloud into tokens, typically by voxelizing the space at a fixed resolution~\cite{yilmaz2026volt}, grouping nearest points around a sampled center~\cite{yu2022pointbert, pang2023masked}, or serializing points along a space-filling curve and splitting the sequence into fixed-length windows~\cite{wang2023octformer, wu2024point}. All of these strategies partition the scene according to geometric priors at the cost of semantic coherence.

Furthermore, these strategies tend to allocate tokens to objects based on size, not semantic information.  For instance, walls or floors are large but semantically uniform, whereas smaller objects tend to have high variability.
Rather than rely on geometric inductive biases, 3D tokens should partition the scene for semantic coherence, allocating more tokens to complex regions and following semantic boundaries (see \cref{fig:teaser}).

Content-adaptive tokenization has been explored in other modalities. In language, Byte Latent Transformer~\cite{pagnoni2025byte} places patch boundaries where a small model finds the next byte difficult to predict. 
In images, superpixel-based and hierarchical tokenizers~\cite{lew2024superpixel, aasan2024spitting, aasan2026differentiable} and adaptive patch sizes~\cite{ronen2023vision, choudhury2025accelerating} replace regular grids with tokens that follow image structure.
Although some works have explored adaptive tokenization for 3D~\citep{lu20243dlst, lu2024dtaformer, geist2026ezsp}, they still require a substantial number of tokens and optimize for specific tasks.

To address these limitations, we introduce \textbf{\model} (\textbf{A}daptive \textbf{TO}kens for \textbf{M}asked autoencoding), a self-supervised 3D encoder that learns a partitioning of the scene into tokens based on large changes in semantic content (\cref{fig:method-overview}).
We first train a tokenizer by learning a lightweight network to predict masked points from their surrounding context.
We then place token boundaries where the \emph{surprise}, or difference in predicted content of each point, changes sharply between neighbouring points, so that semantically uniform surfaces are covered by a few large tokens, while detailed regions are split into many smaller ones.
To learn a general representation for the adaptive tokens, we train an encoder with masked autoencoding, a popular self-supervised method in 3D and other domains. Masked modeling allows us to leverage unlabeled scenes and reuse the encoded features for different tasks. 
We minimize leakage from positional embeddings~\cite{wu2025sonata,yan2026mitigating} by masking voxels independent of tokens. 
Since \model allocates more tokens to regions with greater semantic variation and fewer to regions with low variation, it uses significantly fewer tokens than existing works, decreasing the FLOPs and memory required. 
We further evaluate \model on downstream tasks such as segmentation, visual grounding, and question answering and demonstrate comparable performance at greater efficiency.

\noindent In summary, our contributions are as follows.
\begin{itemize}
    \item \model, a label-free tokenizer that places token boundaries where it predicts high change in prediction. \model tokens have greater semantic coherence and are concentrated on regions with semantic variability, without reliance on geometric priors or 3D tasks to learn how to merge regions. We show that adaptive tokens are a promising route for efficient compute and performance in 3D.
    \item A masked autoencoder to learn embeddings for adaptive tokens, masking independent voxels during training to mitigate positional leakage. Our masked modeling strategy improves on training from scratch and can be applied to any token shapes or sizes. \model achieves competitive or better performance in downstream 3D tasks than existing self-supervised and adaptive token methods and is more efficient than state-of-the-art works.
\end{itemize}

\section{Related Work}
\label{sec:related-works}

\mypara{Tokenization for point clouds.}
Point cloud encoders partition point clouds into tokens to pass as input to transformers.
Most point encoders~\citep{qi2017pointnet++, zhao2021point, yu2022pointbert, pang2023masked, hadgi2026patchalign3d, yan2026mitigating} rely on Farthest Point Sampling (FPS) to choose anchor points and kNN clustering to assign points to each anchor. This creates spatially distributed tokens which cover the scene but will not assign more tokens to semantically variable regions which benefit from greater representation.
Other works~\citep{choy2019minkowskinet, wu2024point, yang2025swin3d, yilmaz2026volt, huang2025leovl} explore voxelization, grouping points into the voxels of a 3D grid. Voxels can also arbitrarily split semantically uniform regions into separate tokens and can easily explode to a large number of tokens.
A third line of work serializes points with space-filling curves such as Hilbert curves~\citep{wang2023octformer, wu2024point, liang2024pointmamba, wu2025sonata}. Nearby points will tend to be close on the curve, but serialization imperfectly captures spatial distances.
In all of these approaches, the number and shape of tokens depend only on geometry, not scene content.

\mypara{Adaptive tokenization for 2D images.}
While image tokenization in state-of-the-art vision-language models (VLMs) uses fixed-size rectangular grid patches~\citep{bai2025qwen3} due to their simplicity and effectiveness at scale, other works have demonstrated the potential for tokens that group pixels by similar semantic content.
Many works use training-free algorithms for coarse segmentation~\citep{chen2024subobject, lew2024superpixel, aasan2024spitting, ronen2023vision}, such as boundary algorithms or greedy clustering to group pixels semantically. 
\citet{aasan2026differentiable} proposes an end-to-end learnable method for clustering pixels into tokens.
We take inspiration from these works to develop our own method for adaptive tokenization. Although adaptive methods have not seen as much success in large VLMs, 3D point clouds have a more irregular structure and sparsity along with significant redundancy, making them a prime candidate for adaptive tokenization.

\mypara{Adaptive tokenization for point clouds.}
Recent works have adapted tokens to the content of the scene to reduce redundancy and achieve semantic coherence. 
One line of work groups points into superpoints prior to encoding. Superpoint Transformer~\citep{robert2023efficient} builds a hierarchy of superpoints by minimizing an energy over geometric and colour features, and EZ-SP~\citep{geist2026ezsp} learns this partition with a lightweight network to make it faster. 
Another line of work uses a standard tokenizer but merges or prunes tokens downstream. GitMerge3D~\citep{tran2026gitmerge3d} learns an energy function to merge redundant tokens within PTv3~\citep{wu2024point}. Other works cluster similar tokens~\citep{jiang2026proxy3d, lin2026efficient3d} or prune irrelevant voxels~\citep{guo2025tsp3d}. 
These methods reduce the cost of a network trained for a given task, but they start from a large number of tokens.
In contrast, \model learns to tokenize without labels, partitioning the scene before encoding based on semantic coherence and variation rather than purely geometry.

 \mypara{3D representation learning.}
 Self-supervised learning without explicit 3D labels has been studied for training models on 3D datasets.
 Attempts to learn 3D representations have included distillation of 2D features or self-distillation~\citep{wu2025sonata, zhang2026concerto, hadgi2026patchalign3d}, contrastive learning~\citep{hadgi2026patchalign3d, geist2026ezsp}, feature space prediction~\citep{hu20243djepa, arnaud2025locate3d}, and scene reconstruction~\citep{chen2023pointgpt}. 
 Within reconstruction, we focus on masked modeling, in which the model learns representations of visible tokens to predict the raw content of masked regions of the scene~\citep{wang2021occo, yu2022pointbert, liang2024pointmamba}. 
 Recent work has particularly tried to solve the problem of positional leakage, in which the positional embeddings of tokens provide a strong signal for the original points and thus reduce reliance on the visible token representations~\citep{pang2023masked, xiao2026pointmadi, yan2026mitigating}.
 While most masked modeling methods use standard tokenizers such as FPS and kNN, we use adaptive tokens. These present a unique challenge for positional leakage since fewer inductive biases can be assumed about the token positions, but we mitigate this using a simple independent masking strategy.

\section{Approach}
 \label{sec:method}

 \begin{figure*}[t]
    \centering
    \includegraphics[width=\textwidth]{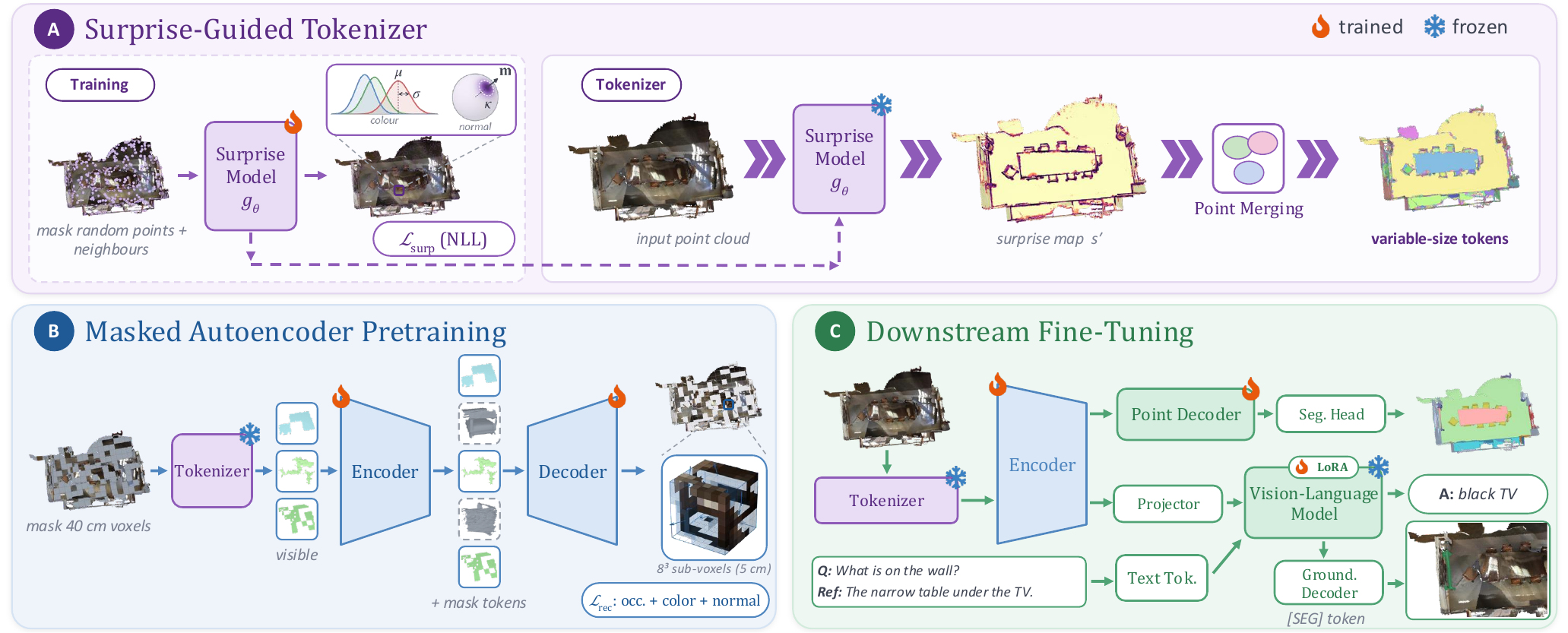}
    \caption{\textbf{\model architecture.} 
    (A) A surprise model predicts the colour (Gaussian) and normal (von
Mises--Fisher) distributions of masked points. We use the difference in predicted distribution from the surprise model to compute a \emph{surprise} value for each point and apply graph merging to build adaptive tokens. 
    (B) An encoder is pretrained on these tokens with self-supervised masked autoencoding, using independent voxel masking to limit positional leakage. 
    (C) We finetune the encoder with task-specific heads for downstream tasks.}
    \label{fig:method-overview}
\end{figure*}

Given a 3D scene as a point cloud with colors and normals, \model first partitions it into \emph{adaptive} tokens that group semantically similar points (\cref{sec:tokenizer}). The tokens are then encoded by a masked autoencoder for downstream tasks (\cref{sec:mae}).  See \cref{fig:method-overview}.

\subsection{Surprise-Guided Tokenizer}
\label{sec:tokenizer}
Current tokenizers~\cite{wu2024point, yilmaz2026volt} partition a scene into patches based on geometric priors such as token size. As a result, large objects with low semantic variation, such as walls, receive many tokens, while tokens at boundaries often mix several objects.
We design our tokenizer under three requirements:
\emph{(i)}~it is trained without labels;
\emph{(ii)}~the number and size of tokens are determined by the scene content; and
\emph{(iii)}~token boundaries follow changes in the scene content rather than a fixed grid. 
Inspired by \citet{pagnoni2025byte}, we train a \emph{surprise model} that predicts masked points from their neighbours (\cref{sec:surprise-model}). Token boundaries are placed where its predictions change sharply (\cref{sec:merging}).
\Cref{fig:method-overview}a shows how our tokenizer is trained and used.

\subsubsection{Surprise Model}
\label{sec:surprise-model}

To find where the content of a scene changes, we train a small model to predict a masked point given the visible context.
Inside regions of low semantic variation (\eg a plain wall), neighbouring points share the same context, so the model will tend to make the same prediction for each point.
At a semantic boundary (\eg where the picture frame meets the wall), the context differs on each side, and the prediction changes from one point to the next. This change marks token boundaries. 

Formally, given a point cloud $\mathcal{X}$ with 
positions $\mathbf{P}_{\mathcal{X}} \in \mathbb{R}^{|\mathcal{X}|\times 3}$, 
colours $\mathbf{C}_{\mathcal{X}} \in [0,1]^{|\mathcal{X}|\times 3}$ and 
unit normals $\mathbf{N}_{\mathcal{X}} \in \mathbb{R}^{|\mathcal{X}|\times 3}$, %
we sample a mask $\mathcal{M} \subset \mathcal{X}$ by masking balls of radius $r=\SI{10}{\centi\metre}$ around random centers. A predictor $g_\theta$ receives the visible points
$\mathcal{X}_{\text{vis}} = \mathcal{X} \setminus \mathcal{M}$ and masked point positions
and predicts the masked colours and normals:
\begin{equation}
    [\boldsymbol{\mu}, \boldsymbol{\sigma}, \mathbf{m}, \kappa]_{\mathcal{M}}
    = g_\theta(\mathbf{P}_{\mathcal{M}}; \mathbf{P}_{\mathcal{X}_{\text{vis}}},
      \mathbf{C}_{\mathcal{X}_{\text{vis}}}, \mathbf{N}_{\mathcal{X}_{\text{vis}}}),
\label{eq:predictor}
\end{equation}
where $\mathcal{N}(\boldsymbol{\mu}_x, \operatorname{diag}\boldsymbol{\sigma}^2_x)$ defines a diagonal Gaussian over the colour and
$\operatorname{vMF}(\mathbf{m}_x, \kappa_x)$ a von Mises--Fisher distribution over the normal.
The model minimizes the negative log-likelihood of observed colours and normals,
\begin{equation}
    \mathcal{L}_{\text{surp}}(\theta) = \mathbb{E}_{\mathcal{M}}\, \mathbb{E}_{v \in \mathcal{M}}
    \big[ -\log p_\theta(\mathbf{c}_v, \mathbf{n}_v) \big],
\label{eq:surprise-loss}
\end{equation}
where $p_\theta$ is the product of the two distributions.
The predicted variances let the model express uncertainty toward formulating the surprise score. %

\mypara{Surprise score.} Given $g_\theta$, we next place token boundaries. Using the prediction error directly would be noisy, since texture, sensor noise and lighting also cause errors in real scans. Instead, we use the
\emph{predictive change}, or how much the predicted colour and normal of a point differ from those of its neighbours, which we expect to be high at semantic boundaries and low within coherent regions. As in \citet{pagnoni2025byte}, relative differences normalize the score to the scene's noise level.

For a point $x$ and its $K=16$ nearest points $\mathcal{N}(x)$, we define the predictive change based on the model as
\begin{equation}
\mathrm{pc}(x) = \mathbb{E}_{y \in \mathcal{N}(x)}\bigl[\Delta_{\mathrm{c}}(x,y) + \Delta_{\mathrm{n}}(x,y)\bigr],
\label{eq:predictive-change}
\end{equation}
where $\Delta_{\mathrm{c}} = \|\boldsymbol{\mu}_x - \boldsymbol{\mu}_y\|^2 / 2(\sigma_x^2 + \sigma_y^2)$ captures predicted change in colour and $\Delta_{\mathrm{n}} = \sqrt{\kappa_x \kappa_y}\,(1 - \mathbf{m}_x^\top \mathbf{m}_y)$ likewise for normals.
Thus $\mathrm{pc}(x)$ is high when the expected difference between a point and its neighbour is high.
To include a geometric signal directly from the data, we add the normal variation $\mathrm{nv}(x)$ as
\begin{equation}
\mathrm{nv}(x) = \mathbb{E}_{y \in \mathcal{N}(x)}\bigl[1 - |\mathbf{n}_x^\top \mathbf{n}_y|\bigr],
\label{eq:normal-variation}
\end{equation}
which is large when the average angle between the normals is large.
We normalize the scales of and combine $\mathrm{pc}(x)$ and $\mathrm{nv}(x)$ to $s(x) \in [0,1]$.
During inference, we mask random balls until each point has been masked twice, capped at $P=32$ masks, and average predictions over each point.

\subsubsection{Point Merging}
\label{sec:merging}
Finally, we merge points into tokens using the surprise score $s$ by graph-based merging~\cite{felzenszwalb2004efficient}.
We define nodes as points and edges defined by kNN. We assign to edge $(x,y)$ a symmetric weight $w_{xy} = w_{yx} = \max(s(x), s(y))$.
Following prior work~\citep{felzenszwalb2004efficient,canny1986computational}, we start with each point as its own region and merge regions by edges if $w_{xy}$ is lower than a threshold $\tau_{\text{low}}$. We further apply hysteresis: we merge regions more readily if the regions are still small to avoid under-tokenizing the scene, capped by a higher threshold $\tau_{\text{high}}$. 
Formally, we join regions $X$ and $Y$ across $(x,y)$ if
\begin{equation}
\begin{gathered}
    w_{xy} \le \tau_{\text{low}} \lor \big( w_{xy} < \tau_{\text{high}} \land w_{xy} \le \operatorname{W}_{\text{min}}(X, Y) \big), \\
    \operatorname{W}_{\text{min}}(A, B) = \min\big( \operatorname{W}(A) + \tfrac{c}{|A|},\ \operatorname{W}(B) + \tfrac{c}{|B|} \big),
\end{gathered}
\label{eq:merge}
\end{equation}
where $\operatorname{W}(R)$ is the largest edge weight merged inside $R$ so far, $|R|$ is its number of points, and $c$ is the merge constant for controlling the scaling of the higher threshold.
We clean the tokenization by merging thin boundary regions and regions with fewer than $m$ points.

\subsection{Masked Modeling}
  \label{sec:mae}
  We train an encoder for our tokenizer through self-supervised learning. Inspired by existing works~\citep{he2022masked, feichtenhofer2022masked}, we train a masked autoencoder (MAE) with minimal inductive biases or auxiliary losses. The scene is first masked and tokenized. Visible tokens are encoded into features, and then the decoder uses the encoded features and masked token positions to predict the masked content. 
  
  \mypara{The problem of positional leakage.} Unlike images, which are dense and typically regular in shape, point clouds are sparse and 3D tokens are irregularly shaped and only present at regions with points. By predicting masked tokens, the 3D MAE must predict their points' positions, which is highly correlated, in addition to colours and normals.
  Because of this, existing approaches have suffered from positional leakage~\citep{yan2026mitigating}, in which positional embeddings and token boundaries create a shortcut to avoid learning a strong encoder. Existing work attempts to tackle this using additional loss objectives~\citep{zhang2024pcp, zha2024pointfemae, zhang2025pqae}, but we find a simple solution by masking regions independently of the token boundaries.
  
  Specifically, we deviate from the prior work as follows: given the point cloud, we randomly mask voxels $\mathcal{M}_{\mathcal{V}}\subset \mathcal{V_{\text{mae}}}$, keeping the voxels independent of the tokens and allowing them to correspond to empty regions. 
  We apply tokenization to the visible point cloud after masking to ensure that they do not encode points in $\mathcal{M}_{\mathcal{V}}$.
  To construct patch embeddings, we apply attention to the points within each token, encoding each point by its colour, normal, and relative position within the token, and pool the representations into embeddings.
  We encode position as 3D RoPE embeddings based on the token centroids, similar to \citet{yilmaz2026volt}.
  We use a multi-layer decoder to reconstruct the occupancy and features of each masked voxel, as the compression of the scene into few, large tokens makes it more difficult to predict the original features.
  We augment the voxel grid through small translations and scaling to ensure that the model does not learn the boundaries of the scene based on the alignment and size of $\mathcal{V_{\text{mae}}}$.
  The architecture for masked modeling is shown in \cref{fig:method-overview}b.
  
  \mypara{Reconstruction loss.} Since each $v\in \mathcal{M}_{\mathcal{V}}$ can contain zero or more points, we construct the loss around predicting the colour, normal, and occupancy of a subvoxel grid applied to each $v$, equally weighted. 
  We define the colour loss $\mathcal{L}_{\text{col}}$ as the L2 loss and the normal loss $\mathcal{L}_{\text{norm}}$ based on the cosine similarity over each subvoxel.
  For occupancy, we compute an unsigned distance loss $\mathcal{L}_{\text{occ}}$ based on the distance of each voxel, similar to the hinged L1 loss of \citet{park2019deepsdf}. 

  \mypara{Downstream Tasks.} To apply our learned representation in downstream 3D tasks, we integrate our encoder with downstream models (\cref{fig:method-overview}c). 
  For segmentation, we train a point decoder that first projects the token feature to its constituent voxels with its corresponding position offset and then maps the features to points after two layers. 
  For visual grounding and question answering, we follow \citet{deng20253dllava} and integrate \model with a 2D vision-language model (VLM) to leverage its language and vision reasoning. We use a projector network to map features to the VLM. To support dense prediction for visual grounding, we output a \texttt{[SEG]} token which we feed into a decoder. We optimize the model with LoRA~\citep{hu2021lora} finetuning.

\section{Experiments}
\label{sec:experiments}

 We first evaluate the performance of \model on downstream 3D tasks (\cref{sec:experiments-tasks}). We then analyze the tokenizer (\cref{sec:experiments-tokenization}) and masked autoencoder (\cref{sec:experiments-mae}) to understand their respective insights.

 \mypara{Implementation Details.} 
The surprise model $g_\theta$ is a sparse 3D U-Net with 3.2M parameters. We train the tokenizer on ScanNet~\cite{dai2017scannet}, ScanNet++~\cite{yeshwanth2023scannetpp}, and ARKitScenes~\cite{dehghan2021arkitscenes}, matching \citet{yilmaz2026volt}. We experiment with several settings for the merge constant and minimum token size to analyze performance under different sizes of tokens.
For the MAE, we use the Volt-B~\cite{yilmaz2026volt} architecture as the encoder and pretrain on the same datasets along with S3DIS~\cite{armeni2016s3dis}.
For visual grounding and question answering, we finetune with LLaVA-1.5-7B~\citep{liu2023llava}, for comparison with 3D-LLaVA~\citep{deng20253dllava}, and Qwen2.5-VL-7B~\citep{bai2025qwen25vl}.
We train the MAE for 400 epochs, or until convergence, using only 4 L40S GPUs over 80 hours. We further finetune the segmentation models for 200 epochs (60 hours). Due to the low number of tokens required, we have more flexibility to train \model on low-memory GPUs.
Further details can be found in the Supplementary.

 \subsection{Applications}
 \label{sec:experiments-tasks}

 \begin{table*}[htb]
    \centering
    \caption{\textbf{Semantic segmentation.} We evaluate \model on segmentation against prior works using mIoU. We also report the GFLOPs, memory (GiB), and number of tokens used by each method on average per ScanNet scene, with multipliers relative to \model ($c=1.0, m=50$).  For \model, $c$ is the merging constant of \cref{eq:merge} and $m$ the minimum number of points per token; larger values gives fewer, larger tokens. Joint training for PTv3~\citep{wu2024point} includes the same datasets as Volt-B~\citep{yilmaz2026volt}. We achieve equal or better performance than other \hltext[hlA]{MAE} and \hltext[hlB]{adaptive} token methods while remaining competitive against methods that use significantly more tokens or training data.}
  \label{tab:results-main-seg}
    \resizebox{\linewidth}{!}{
    \begin{tabular}{l rrr rrrr}
    \toprule
                & GFLOPs $\downarrow$ & Mem $\downarrow$ & Tokens $\downarrow$ & ScanNet20 $\uparrow$ & ScanNet200 $\uparrow$ & ScanNet++ $\uparrow$ & S3DIS Area 5 $\uparrow$ \\
    \midrule
        PointNeXt-XL~\citep{qian2022pointnext} & 796\loss{1.7} & 3.77\loss{2.7} & 140k\loss{416.7} & 71.5 & - & - & 70.5 \\
        PTv3~\citep{wu2024point} & 816\loss{1.7} & 10.07\loss{7.2} & 140k\loss{416.7} & 77.5 & 35.2 & 48.8 & 74.7 \\
        PTv3, joint~\citep{wu2024point} & 816\loss{1.7} & 10.07\loss{7.2} & 140k\loss{416.7} & 79.1 & 37.5 & - & - \\
        OctFormer~\citep{wang2023octformer} & 1{,}050\loss{2.2} & 3.56\loss{2.5} & 50k\loss{148.8} & 75.7 & 32.6 & 46.0 & - \\
        Volt-S~\citep{yilmaz2026volt} & 1{,}890\loss{4.0} & 4.52\loss{3.2} & 8.7k\loss{25.9} & 80.2 & 38.1 & - & - \\
        Volt-B~\citep{yilmaz2026volt} & 4{,}483\loss{9.6} & 9.28\loss{6.6} & 8.7k\loss{25.9} & 80.5 & 40.0 & 49.5 & - \\
    \midrule
        \hlrow[hlB] EZ-SP$^\dagger$~\citep{geist2026ezsp} & - & - & 6.4k\loss{19.0} & - & - & - & 69.6 \\
        \hlrow[hlB] GitMerge3D~\citep{tran2026gitmerge3d} & 1{,}084\loss{2.3} & 3.39\loss{2.4} & 28k\loss{83.3} & 78.9 & 30.9 & - & 73.5 \\
        \hlrow[hlB] SPT$^\dagger$~\citep{robert2023efficient} & - & - & 3.2k\loss{9.5} & - & - & - & 68.9 \\
    \midrule
        \hlrow[hlA] MPL-MAE~\citep{yan2026mitigating} & 10{,}179\loss{21.8} & 3.07\loss{2.2} & 42k\loss{125.0} & 66.1 & 24.2 & - & 61.1 \\
        Sonata~\citep{wu2025sonata} & 1{,}172\loss{2.5} & 10.59\loss{7.6} & 140k\loss{416.7} & 79.4 & 36.8 & 43.7 & 76.0 \\
        Utonia~\citep{zhang2026utonia} & 1{,}377\loss{2.9} & 8.03\loss{5.7} & 140k\loss{416.7} & 81.1 & 39.6 & 49.0 & 78.1 \\
    \midrule
        \textbf{\model} \small{($c=0.5, m=10$)}          & \textbf{793}\loss{1.7} & \textbf{1.71}\loss{1.2} & \textbf{1{,}578}\loss{4.7} & 77.4 & 36.1 & 47.2 & 74.7 \\
        \textbf{\model} \small{($c=1.0, m=20$)}          & \textbf{556}\loss{1.2} & \textbf{1.43}\loss{1.0} & \textbf{728}\loss{2.2} & 76.8 & 35.6 & 46.9 & 76.1 \\
        \textbf{\model} \small{($c=1.0, m=50$)}          & \textbf{467}\gain{1.0} & \textbf{1.40}\gain{1.0} & \textbf{336}\gain{1.0} & 74.9 & 33.7 & 44.8 & 73.4 \\ %
    \bottomrule
    \end{tabular}
    }
        \par\vspace{2pt}
    {\footnotesize\raggedright $^\dagger$GFLOPs and Mem not reported: most of the computation runs on the CPU, so GPU cost does not reflect the full cost.\par}
\end{table*}
 \begin{table}[t]
    \centering
    \caption{\textbf{Visual grounding and question answering.} Accuracy at IoU 0.25 and 0.50 on
    ScanRefer~\citep{chen2020scanrefer}, CIDEr on ScanQA~\citep{azuma2022scanqa} and exact match on
    SQA3D~\citep{ma2022sqa3d}, with the GFLOPs and peak memory (GiB) of one query. Our method beats \hltext[hlC]{3D-LLaVA}~\citep{deng20253dllava}, the closest comparison, in QA tasks and beats \hltext[hlB]{adaptive} and \hltext[hlA]{SSL} methods on most metrics. For \model, the VLM's GFLOPs are in brackets.}
    \label{tab:results-main-vg-qa}
    \resizebox{\linewidth}{!}{
    \begin{tabular}{l rr rr r r}
    \toprule
        & & & \multicolumn{2}{c}{ScanRefer} & ScanQA & SQA3D \\
        \cmidrule(lr){4-5}
        & GFLOPs$\downarrow$ & Mem$\downarrow$ & @0.25 & @0.50 & C & EM \\
    \midrule
        ScanRefer~\citep{chen2020scanrefer} & 26.7 & 0.25 & 43.2 & 26.7 & - & - \\
        ScanQA~\citep{azuma2022scanqa} & 27.0 & 0.26 & - & - & 64.9 & 47.2 \\
        Video-3D LLM~\citep{zheng2025video3dllm} & 135k & 21.2 & 58.1 & 51.7 & 102.1 & 58.6 \\
        \hlrow[hlC] 3D-LLaVA~\citep{deng20253dllava} & 2.63k & 14.97 & 55.6 & 46.3 & 92.6 & 54.5 \\
        LLaVA-3D~\citep{zhu2025llava3d} & 29.3k & 15.1 & 50.1 & 42.7 & 103.1 & 60.1 \\
        Qwen-3D~\citep{lin2026qwen} & 318k & 8.2 & 62.2 & 55.3 & 93.4 & 55.8 \\
    \midrule
        \hlrow[hlB] Efficient3D~\citep{lin2026efficient3d} & 228k & 12.7 & 56.7 & 51.0 & 88.1 & 54.0 \\
        \hlrow[hlB] LEO-VL~\citep{huang2025leovl} & - & - & 60.0 & 20.6 & 100.4 & 60.8 \\
        \hlrow[hlB] TSP3D~\citep{guo2025tsp3d} & 60.5 & 1.00 & 56.5 & 46.7 & - & - \\
    \midrule
        \hlrow[hlA] Locate-3D~\citep{arnaud2025locate3d} & 2.15M & 10.8 & 59.9 & 49.6 & - & - \\
    \midrule
        \textbf{\model (LLaVA-1.5)} & 583 (+16.4k) & 1.60 (+13.6) & 51.6 & 40.7 & 93.0 & 54.8 \\
        \textbf{\model (Qwen2.5)} & 570 (+16.3k) & 1.60 (+15.2) & 62.2 & 50.1 & 88.6 & 55.1 \\
    \bottomrule
    \end{tabular}
}
\end{table}

 We evaluate the utility of our adaptive tokens for downstream 3D tasks including segmentation, visual grounding, and question answering to show the benefit of semantically coherent tokens in 3D applications.

 \mypara{Baselines.}
 In each of the tasks, we compare against three groups of methods,  
 (\emph{i}) state-of-the-art tokenization methods, including kNN-based methods~\citep{qian2022pointnext}, serialization-based methods~\citep{wu2024point, wang2023octformer, zhang2026utonia}, and voxel-based methods~\citep{yilmaz2026volt}; 
 (\emph{ii}) adaptive tokenization methods, including EZ-SP~\citep{geist2026ezsp}, GitMerge3D~\citep{tran2026gitmerge3d}, TSP3D~\citep{guo2025tsp3d}, and Efficient3D~\citep{lin2026efficient3d} to demonstrate the value of our adaptation and evaluate performance at similar compute budgets; and
 (\emph{iii}) self-supervised methods, including MAE methods~\citep{yan2026mitigating}, self-distillation methods such as Sonata~\citep{wu2025sonata}, and JEPA-based methods such as Locate 3D~\citep{arnaud2025locate3d}.

 \begin{tcolorboxinsight}
     Using the \model tokenizer achieves competitive performance on downstream 3D tasks compared to state-of-the-art while using significantly less compute and memory.
 \end{tcolorboxinsight}

 \mypara{Semantic segmentation.}
 We evaluate the base semantic content of the tokens through segmentation. We follow \cite{yilmaz2026volt} and evaluate mIoU on ScanNet~\citep{dai2017scannet}, ScanNet200~\citep{rozenberszki2022scannet200}, and ScanNet++~\citep{yeshwanth2023scannetpp}. For comparison against additional work, we also evaluate on S3DIS~\citep{armeni2016s3dis}.
 We find in \cref{tab:results-main-seg} that \model achieves competitive performance with most state-of-the-art methods while using fewer FLOPs and memory. In particular, \model beats other MAE methods and is close to Volt~\citep{yilmaz2026volt} with similar training data. In addition, \model matches or beats existing adaptive tokenization methods with fewer tokens. While Sonata~\citep{wu2025sonata} and Utonia~\citep{zhang2026utonia} achieve better performance, they both train on much larger datasets than \model. We further observe low performance degradation with a higher minimum token size $m$.

 \mypara{Visual grounding and question answering.}
 We use visual grounding (VG) and question answering (QA) to demonstrate the ability to ground language in the scene tokens and integrate with VLMs. 
 We evaluate the accuracy at 0.25 and 0.50 IoU on ScanRefer~\citep{chen2020scanrefer}, the CIDEr score for ScanQA~\citep{azuma2022scanqa}, and the exact match (EM) for SQA3D~\citep{ma2022sqa3d}. 
 For visual grounding, to match existing methods, we convert the output segmentation mask into a bounding box prediction on the largest connected component, but unlike recent work, we do not require a separate object proposal model.
 We show the results in \cref{tab:results-main-vg-qa}. 
 We find that \model achieves better performance with more efficient compute than most of the higher performing works. It slightly improves on 3D-LLaVA~\citep{deng20253dllava} in QA tasks and is comparable with the adaptive token models optimized specifically for their tasks. For VG, we match the best method Qwen-3D~\citep{lin2026qwen} in ScanRefer accuracy at IoU 0.25. Even without image features, data for supervision, or object proposals, \model still shows competitive performance across more complex 3D tasks.

 \mypara{\model is more efficient than existing works.}
 We measure efficiency by the number of scene tokens, the FLOPs of one inference, and peak GPU memory (Tab.~\ref{tab:results-main-seg}). 
 \model is the least compute intensive of all of the methods, with 5.7$\times$ fewer GFLOPs than Volt~\citep{yilmaz2026volt}, its closest work, and up to 1.7$\times$ fewer GFLOPs than GitMerge3D~\citep{tran2026gitmerge3d}, another adaptive tokenization method. Furthermore, unlike GitMerge3D, \model reduces tokens before the encoder rather than inside it, taking full advantage of its low token count. 
 We also use less memory, at 1.8$\times$ less GiB and at least 2.0$\times$ fewer tokens than the next most efficient method, making it easier to train and run inference for our method.
 
\subsection{Tokenization}
\label{sec:experiments-tokenization}

\begin{figure}[t]
\centering
\includegraphics[width=\linewidth]{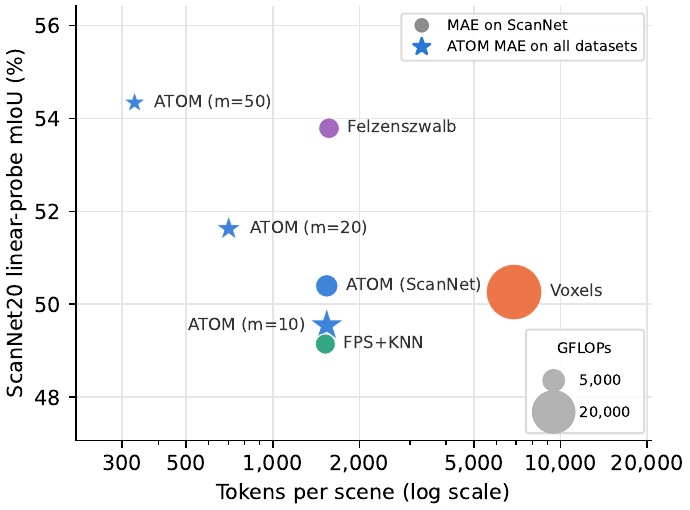}
\caption{\textbf{Tokenizer ablation.} We compare linear probe mIoU on ScanNet20 between \model and other tokenizers trained with MAE. We find that more semantically adapted tokens achieve higher mIoU, and \model uses the least number of tokens with comparable GFLOPs.}
\label{fig:main-experiments-tokenizer-ablation}
\end{figure}
\begin{table}[t]
\centering
\caption{\textbf{Semantic coherence and token allocation} on 54 ScanNet~\citep{dai2017scannet} scans. Coherence:
purity, small-object recall (SR), and boundary recall (BR), precision (BP) and F1 (BF1). Allocation: share of tokens on
low-variability (\emph{LV}) objects (\eg floors and walls make up 60\% of the voxels), tokens ratio for complex over simple object (\emph{COR}), and tokens per point in cluttered over sparse scenes (\emph{CLR}). We evaluate PTv3 at various levels of the U-Net, including its coarsest stage. At the same count as FPS, \model's tokens are purer, follow boundaries more closely and favour complex objects.
}
\label{tab:main}
\small
\setlength{\tabcolsep}{3pt}
\resizebox{\linewidth}{!}{
\begin{tabular}{@{}lrrrrrr|rrr@{}}
\toprule
& & \multicolumn{5}{c|}{Coherence} & \multicolumn{3}{c}{Allocation} \\
Tokenizer & Tokens & Purity & SR & BR & BP & BF1 & LV$\downarrow$ & COR$\uparrow$ & CLR$\uparrow$ \\
\midrule
PTv3 (8\,cm) & 9,036\loss{34.1} & 97.3 & 99.9 & 99.4 & 10.3 & 18.7 & - & - & - \\
PTv3 (16\,cm) & 2,325\loss{8.8} & 94.0 & 98.1 & 76.2 & 10.0 & 17.7 & - & - & - \\
PTv3 (32\,cm) & 580\loss{2.2} & 86.8 & 87.9 & 43.8 & 9.5 & 15.6 & 60 & 0.7$\times$ & 1.02$\times$ \\
Volt (10\,cm) & 5,849\loss{22.1} & 96.4 & 99.8 & 95.7 & 10.2 & 18.4 & 59 & 0.7$\times$ & 1.02$\times$ \\
Felzenszwalb~\citep{felzenszwalb2004efficient} & 1,464\loss{5.5} & 95.7 & 97.5 & 83.2 & 11.6 & 20.4 & 58 & 0.7$\times$ & 1.04$\times$ \\
FPS (\# of \model, $m{=}10$) & 1,229\loss{4.6} & 93.2 & 96.4 & 58.2 & 9.7 & 16.4 & 61 & 0.7$\times$ & 1.13$\times$ \\
FPS (\# of \model, $m{=}20$) & 572\loss{2.2} & 89.7 & 89.8 & 41.4 & 9.5 & 15.0 & 61 & 0.7$\times$ & 1.13$\times$ \\
FPS (\# of \model, $m{=}50$) & 265\gain{1.0} & 84.6 & 77.9 & 28.4 & 9.4 & 13.8 & 62 & 0.7$\times$ & 1.13$\times$ \\
\midrule
\model ($c{=}0.5$, $m{=}10$) & 1,229\loss{4.6} & 93.9 & 98.7 & 89.9 & 18.2 & 29.5 & 36 & 1.8$\times$ & 1.13$\times$ \\
\model ($c{=}1$, $m{=}20$) & 572\loss{2.2} & 93.3 & 97.2 & 82.3 & 19.8 & 31.1 & 33 & 1.9$\times$ & 1.13$\times$ \\
\model ($c{=}1$, $m{=}50$) & 265\gain{1.0} & 92.5 & 91.9 & 71.8 & \textbf{23.2} & \textbf{34.2} & \textbf{29} & \textbf{2.2$\times$} & 1.13$\times$ \\
\bottomrule
\end{tabular}
}
\end{table}
\begin{figure}[t]
\centering
\includegraphics[width=\linewidth]{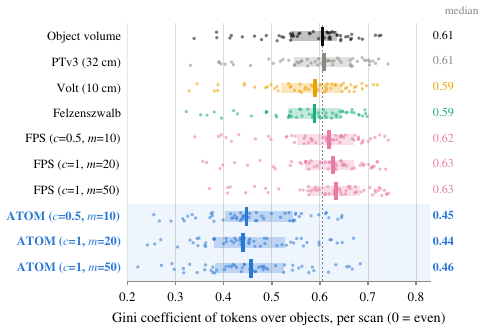}
\caption{\textbf{Spread of tokens over objects.} Gini coefficient of tokens per GT object within each test scan (dots; bars: median). Lower values indicate objects have similar numbers of tokens. Other tokenizers allocate objects based on object volume (top row), whereas \model spreads them more evenly over the objects of a scene.}
\label{fig:gini}
\end{figure}
\begin{table}[t]
\centering
\caption{\textbf{Tokenizer ablations} at two settings of \model. We compare against ablations of the surprise score, including alternative combinations with predictive change (\emph{pc}) and normal variation (\emph{nv}),  %
as well as ablations of the point merging strategy. The overall token quality of \model is the best in each setting across all metrics compared to the ablations.}
\resizebox{\linewidth}{!}{
\begin{tabular}{l rccc rccc}
\toprule
& \multicolumn{4}{c}{$c{=}0.5$, $m{=}10$} & \multicolumn{4}{c}{$c{=}1$, $m{=}20$} \\
\cmidrule(lr){2-5}\cmidrule(lr){6-9}
Variant & Tok & Purity & SR & BP & Tok & Purity & SR & BP \\
\midrule
\textbf{\model (Ours)} & 1,236 & 94.0 & 99.0 & 18.1 & 575 & \textbf{93.4} & 96.5 & 19.7 \\
\midrule
\multicolumn{9}{l}{\textit{Surprise score (tuned to match token count within 10\%)}} \\
nv only & 973 & 83.6 & 96.3 & 18.9 & 483 & 82.7 & 93.3 & 19.8 \\
pc only & 871 & 58.7 & 95.8 & \textbf{21.1} & 567 & 57.9 & 93.1 & \textbf{22.1} \\
NLL + nv & 1,170 & 83.0 & 99.0 & 17.0 & 611 & 81.9 & \textbf{97.7} & 18.6 \\
1 uncertainty / scan & 1,093 & 92.1 & 97.1 & 18.3 & 534 & 91.5 & 94.0 & 19.6 \\
Sonata + nv & 1,354 & 83.3 & \textbf{99.5} & 16.1 & 600 & 82.2 & 97.2 & 17.7 \\
\midrule
\multicolumn{9}{l}{\textit{Merging (use same $c$ and $m$ as \model)}} \\
No hysteresis & 882 & \textbf{94.7} & 97.7 & 17.3 & 618 & 92.7 & 96.7 & 16.3 \\
No ridge dissolution & 734 & 93.3 & 97.7 & 18.7 & 347 & 92.6 & 93.4 & 20.6 \\
\bottomrule
\end{tabular}
}
\label{tab:tokenizer-ablations}
\end{table}

We analyze the allocation and content of \model tokens to validate the distribution of semantic content across tokens and understand the key contributing factors to its downstream performance. We compare against common tokenization schemes, including voxelization (Volt~\citep{yilmaz2026volt}), FPS and kNN~\citep{qi2017pointnet++, pang2023masked}, serialization~\citep{wu2024point}, and oversegmentation~\citep{felzenszwalb2004efficient}.

\begin{tcolorboxinsight}
    \model's tokens follow object boundaries and favour complex objects over large uniform surfaces.
\end{tcolorboxinsight}

 \mypara{Adaptive tokens achieve strong performance at low budget.}
 We compare the linear probe mIoU on ScanNet20 of \model to voxelization, FPS and kNN, and oversegmentation~\citep{felzenszwalb2004efficient} trained with the same MAE. 
 We use a similar voxel resolution to \cite{yilmaz2026volt} and set the number of clusters in FPS to match our method for equal comparison. 
 In \cref{fig:main-experiments-tokenizer-ablation}, we see that \model achieves better performance than FPS with the same number of tokens, demonstrating the value of our adaptive tokens. \model is also competitive with voxels, which require many more tokens, and exceeds Felzenszwalb with $m=50$. While Felzenszwalb achieves strong performance, it was also used in the annotation process for ScanNet, thus biasing it on ScanNet20. 
 We further observe that higher $m$ yields better linear probe mIoU but lower finetuning mIoU (\cref{tab:results-main-seg}), suggesting that smaller tokens can be effective but require more training to extract the semantics from their features.
Overall, this demonstrates the efficiency of \model and value of semantically aligned tokens.

 \mypara{\model has tokens with higher semantic coherence compared to geometric-based works.} 
 We measure semantic coherence on ScanNet through \emph{purity}, the fraction of labeled voxels that belong to the majority instance of their token. Since purity grows with the number of tokens, we compare at equal or larger counts (\cref{tab:main}). 
 We also check if small objects are allocated dedicated tokens by measuring \emph{small-object recall} (SR), the fraction of objects under 1{,}000 voxels (about $0.4$\,m$^2$ of surface) that are the majority label of at least one token. 
 Finally, to measure alignment with semantic boundaries, we compute 
 \emph{boundary recall} (BR) as the fraction of ground-truth (GT) boundary voxels that lie on a token boundary and \emph{boundary precision} (BP) as the fraction of token boundary voxels that lie on the GT boundary.  A voxel is a boundary voxel if any of its 16 nearest voxels belongs to another GT segment or token. 
 
 At every token count, \model achieves a purity $+0.7$ to $7.9$ than FPS, and at 572 tokens, it is $+6.5\%$ purer than PTv3's bottleneck. 
 \model further dedicates tokens to 91.9\% of the small objects compared to 77.9\% for FPS at low token counts, not absorbing them into large tokens. 
 Its boundaries are also placed where objects meet. Its boundary precision, 23.2\%, is at least twice that of other tokenizers (at most 11.6\%), whose boundaries mostly lie internal to objects. While \model does not beat Felzenszwalb, it was used for ScanNet annotation and thus naturally has higher purity.

 \mypara{\model allocates more tokens to regions with semantic variability.}
 We analyze token allocation (\cref{tab:main}, right) on ScanNet by comparing the allocations on large objects with low semantic variability (\eg, floors and walls), with more semantically complex objects.
 We assign each token the majority instance label of its voxels and report the percentage of tokens on low-variability objects versus complex objects.
 We also evaluate the \emph{complex-to-simple ratio} (COR) as the ratio of tokens allocated for complex objects ($\geq 5$ surface orientations) to simple objects ($\leq 2$ orientations) and the \emph{clutter ratio} (CLR) as the ratio of tokens per voxel in cluttered scenes to that of sparse scenes, where cluttered scenes are defined as having the most GT objects per voxel.
 Geometry-based tokenizers allocate by volume, allocating to floors and walls (60\% of scene voxels) 58--63\% of their tokens, whereas only 30\% of \model tokens are floors and walls. 
 The tokens it saves go to complex objects, which receive 1.9$\times$ more tokens than simple objects of the same size, while every fixed tokenizer gives them fewer (0.7$\times$). 

 In \cref{fig:gini}, we show the \emph{Gini coefficient}, which measures the distribution imbalance from 0 to 1, of tokens per object within each scan.  The  coefficient is 0 when every object receives the same number of tokens and high when imbalanced across objects. 
 Since large objects tend to be semantically uniform, a lower value means tokens are allocated more evenly and less by object size. \model has the lowest Gini coefficient, so no single large surface takes most of its tokens.

\mypara{Ablations.} We ablate the surprise score and merging in \cref{tab:tokenizer-ablations}. 
With $c=0.5$ and $m=10$, normal variation alone lowers purity from 94.0 to 83.6, while predictive change alone lowers it to 58.7. While normal variation alone is sufficient for distinguishing most semantic boundaries, predictive change further improves purity beyond geometric signal.
Replacing the predictive change with the NLL of the masked points or Sonata~\cite{wu2025sonata} features also lowers purity (83.0 and 83.3), so the gain comes from comparing neighbouring predictions rather than a pretrained feature space.

 \subsection{Masked Autoencoding}
 \label{sec:experiments-mae}

 \begin{figure}[t]
\centering
\includegraphics[width=0.5\textwidth]{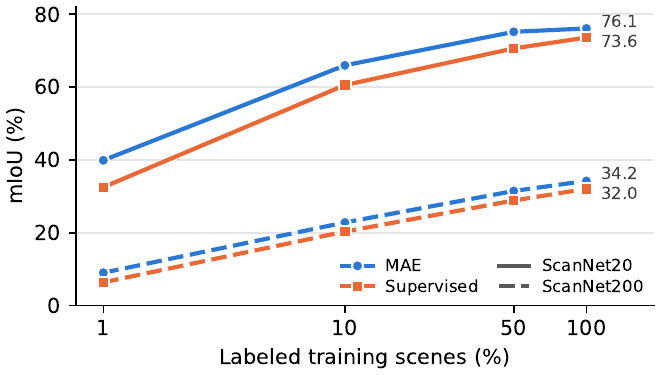}
\caption{\textbf{Masked vs supervised training.} We compare between 1) \model (masked autoencoding with finetuning) and 2) supervised training from scratch for segmentation mIoU on ScanNet20 and ScanNet200 across different percentages of labels. \model achieves higher mIoU at all levels, even with all ScanNet train scenes, and achieves a larger gap with fewer training labels.}
\label{fig:main-experiments-mae-vs-scratch}
\end{figure}
 \begin{figure}[t]
\centering
\includegraphics[width=\linewidth]{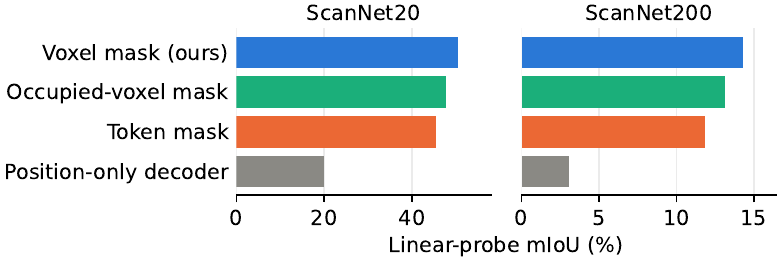}
\caption{\textbf{Masked voxel ablation.} We linearly probe MAE encoders on ScanNet20 and ScanNet200 under different masking strategies to analyze the richness of the learned features. We find that our voxel masking performs the best (+2.6 mIoU on ScanNet20), while strategies with higher positional leakage have worse segmentation performance.}
\label{fig:main-experiments-pos-leakage}
\end{figure}
\vspace{-0.5em}

 Next, we evaluate the quality of the masked autoencoding representation, including the effectiveness of MAE training and the richness of the representation.

 \begin{tcolorboxinsight}
     \model improves through masked modeling over direct supervised learning in downstream tasks.
 \end{tcolorboxinsight}

 \mypara{Masked autoencoding yields better performance over supervised learning.} We compare \model with finetuning against supervised training on ScanNet segmentation to demonstrate the effectiveness of our masked autoencoder, limiting the number of segmented scenes to percentages ranging from 1\% to 100\% to simulate conditions in which we have scene data without ground truth segmentations. We ensure fair comparison by training every model on the same number of scene samples, up to convergence, across MAE or segmentation training. In \cref{fig:main-experiments-mae-vs-scratch}, we find that at every labelled set size, \model achieves a higher mIoU than training the same architecture from scratch, demonstrating the benefit of masked autoencoding on downstream tasks.

 \mypara{Masking independent voxels reduces positional leakage.}
 We compare the masking strategy of \model to 1) occupied voxel masking (\ie masking only voxels with points); 2) token masking, as used in many other methods~\citep{he2022masked, pang2023masked}; and 3) position-only decoding, which zeros out the encoder features. 
 We evaluate the encoders with linear probing~\citep{wu2025sonata} in \cref{fig:main-experiments-pos-leakage} to quantify the richness of the features and find that independent voxel masking, as in \model, yields the best mIoU. Occupied-voxel masking, although not independent of point cloud occupancy, yields close performance since voxels are still independent of token position and shape. Token masking and position-only decoding have the greatest reliance on position information and thus provide the least semantic information.
 We believe independent voxel masking can be generalized to a wide array of tokenization methods and serve as a simple solution for mitigating positional leakage.

\section{Conclusion}
\label{sec:conclusion}
We presented \model, a self-supervised 3D encoder whose tokens are learned from the scene content rather than fixed by geometry. \model allocates fewer tokens to uniform objects and more to semantically variable regions, resulting in fewer tokens overall and greater efficiency than existing works. 
We train a masked autoencoder that mitigates positional leakage through independent voxel masking, achieving competitive or higher performance on segmentation, visual grounding, and question answering. Our work reinforces the principle of learning token boundaries from semantics in 3D rather than relying on geometric inductive biases. We further show that self-supervision is a promising direction over direct supervision and provide a more general means by which to learn rich features for MAEs.

\textbf{Limitations.} While large tokens are competitive in performance and superior in efficiency, it is challenging to decode them for sub-token features. Future work will explore how to better encode features for large, irregular tokens. The masking strategy during inference also requires additional compute to process the scene multiple times, inviting further work into making predictive change more efficient. Finally, future work can extend the training dataset to additional 3D datasets, including synthetic ones, to fully leverage the benefits of self-supervised learning. Ultimately, we believe that this approach is promising for advancing both semantic-based approaches to tokenization and masked modeling.
\section{LLM Usage Statement}

All of the key arguments, ideas, and high level design originated from the authors. Claude was used to aid in research, including writing and reading code and ideating lower-level technical solutions. The authors have reviewed the methods to ensure that the paper accurately represents the implementations used to generate the results in the paper.
Claude was also used to help create figures based on overall design descriptions provided by the authors, with specific visualizations generated by tools or scripts on real data and with real models, and to review the submission for various errors and discrepancies. However, LLMs were not used in the writing or editing of the paper, and the authors have reviewed all visualizations and suggested changes and made corrections manually to ascertain the accuracy of the methods represented.

\section*{Acknowledgement}
\label{sec:acknowledgement}
This work was funded in part by a CIFAR AI Chair and the NSERC Discovery Grant, and enabled by support from the Digital Research Alliance of Canada and a CFI/BCKDF JELF. Additionally, this work has been carried out within the Brain and Machines Flagship Programme of the Italian Institute of Technology.
We thank Tristan Engst, Mehran Aghabozorgi, and Kian Hosseinkhani for the helpful discussions and feedback.

{
    \small
    \bibliographystyle{ieeenat_fullname}
    \bibliography{main}
}

\clearpage

\appendix

\section*{Appendix}

In this appendix, we provide more details on our approach (\cref{supp:sec:approach_details}),  additional experiments (\cref{supp:sec:additional_experiments}), and discussion of when tokens are challenging to separate and to decode (\cref{supp:sec:discussion}). 
We conduct experiments on additional downstream tasks and datasets (\cref{supp:sec:expr_downstream_tasks}); compare with additional tokenization baselines and ablate parameters of our method (\cref{supp:sec:expr_tokenizer}); and analyze the masking ratio, trends in tokenizer settings, and specific decisions in the MAE training (\cref{supp:sec:expr_masked_modeling}). We also provide qualitative analysis of the \model tokens and features.

\section{Approach Details}
\label{supp:sec:approach_details}

We provide details for our tokenizer (\cref{supp:sec:tokenizer_details}), MAE model (\cref{supp:sec:mae_details}), task heads for downstream tasks (\cref{supp:sec:task_heads}), and training details (\cref{supp:sec:implementation_details}).

\begin{figure*}[t]
  \centering
  \includegraphics[width=\textwidth]{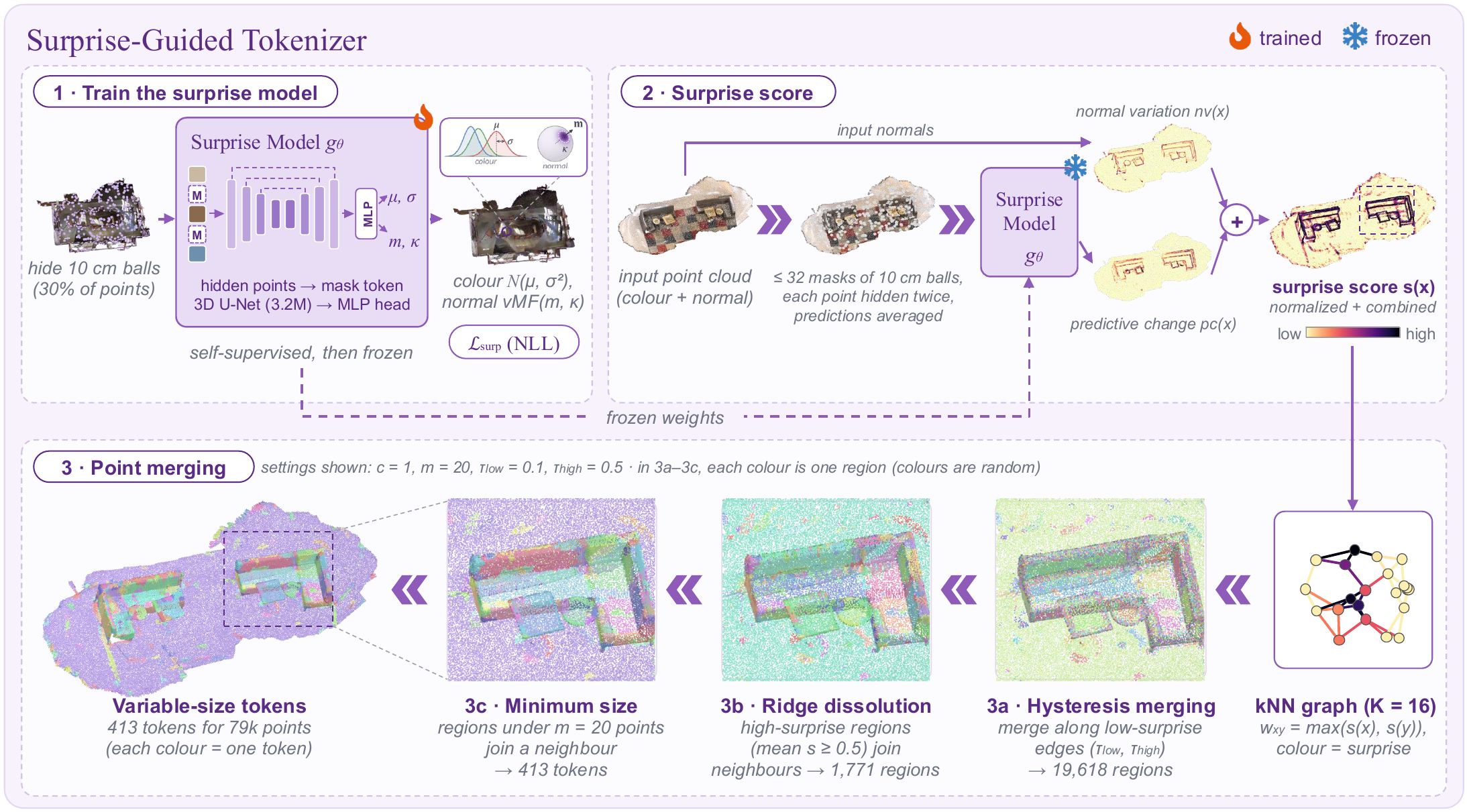}
  \caption{\textbf{Surprise-guided tokenizer} on a held-out ScanNet scan ($c{=}1$, $m{=}20$).
  (1) We first train a surprise model to predict the colour and normal for masked out points.
  (2) The frozen surprise model predicts hidden points over several masks; their predictive change and the normal variation
  give the score $s(x)$. 
  (3) Points are merged on a kNN graph.}
  \label{fig:tokenizer_supp}
\end{figure*}

\subsection{Tokenizer}
\label{supp:sec:tokenizer_details}

In \cref{fig:tokenizer_supp}, we show the architecture of the surprise model $g_\theta$ and illustrate how the tokenizer works step by step. 
The surprise model (top left) is trained to reconstruct the colour and normal distributions of hidden points.
During inference, the surprise model is used to predict the colour and normal distributions of every point over multiple masking iterations. 
We compute the predictive change based on the aggregated surprise model output and the normal variation based on the difference in normals between neighbouring points. We combined and normalize them to generate the surprise score $s(x)$, which is high along object contours and low on large flat surfaces (top right). 
Point merging is then applied to turn the scan points into tokens (bottom). We detail the components and the different steps below.

\mypara{Surprise Model.}
The surprise model $g_\theta$ is trained to predict masked points. When masking points, we replace the colour and normal of every hidden point by a mask token (the embedding for which is learned) and append a binary mask flag. The model $g_\theta$ consists of a sparse 3D U-Net~\cite{choy2019minkowskinet} with four down-sampling and four up-sampling stages that encode the scene, and a two layer MLP head that maps the 48-dimensional feature of each hidden voxel to the colour mean $\boldsymbol{\mu}$ and the log-variance $\log\sigma^2$, and the normal direction $\mathbf{m}$ and log-concentration $\log\kappa$.

\mypara{Training.}
\label{sec:tokenizer_training}
We train $g_\theta$ in a self-supervised setting. Each sample hides balls of radius $r$ around random centers, until $\tau_{\text{ball}}$ of the points are hidden. 
We preprocess the scene by subsampling points over a $\SI{2}{\centi\metre}$ voxel grid, as in prior work~\citep{wu2024point, wu2025sonata, zhang2026utonia}.
We augment with random rotations (up to $\pm180^\circ$ around $z$ and $\pm2.8^\circ$ around $x$ and $y$, each with probability 0.5), scaling in $[0.9, 1.1]$, random flips and a random crop of at most 120k voxels. 
We train for 20 epochs with batch size 8 on one GPU, using AdamW (learning rate $2\times10^{-3}$, weight decay 0.05) and a one-cycle schedule with 5\% warm-up and cosine decay.

\mypara{Inference.} 
The frozen model is run on sampled masks as during tokenizer training, until every point has been hidden twice or $P{=}32$ passes are reached. For each point, the predicted $\boldsymbol{\mu}$, $\log\sigma^2$, $\mathbf{m}$ and $\log\kappa$ are averaged over the passes in which it was hidden.

\mypara{Surprise score.}
$pc(x)$ and $nv(x)$ are computed over the $K=16$ nearest points. Since they have different units, we combine the mean of their ranks within the scene and rescale the result to
\begin{equation}
  s(x) = \mathrm{clip}\big((\bar{r}(x) - s_\text{lo}) / (s_\text{hi} - s_\text{lo}), 0, 1\big),    
\end{equation}
where $s_\text{lo}$ and
$s_\text{hi}$ are the median and 99th percentile over the selection scans, respectively.

\mypara{Merging.} 
Following the graph merging of \citet{felzenszwalb2004efficient}, edges are sorted by increasing $w_{xy}$ and processed once with union-find, joining two regions when \cref{eq:merge} holds. Two clean-up steps follow. 
\emph{Ridge dissolution:} we merge thin regions along a boundary with a score at least $\tau_\text{high}$ with the closest region by graph edges.
\emph{Minimum size:} a second pass over the sorted edges merges every region with fewer than $m$ points into the neighbour across its lowest-weight edge. 

\mypara{Why not equal information per token?}
A natural alternative to merging is to give every token the same total surprise, by growing regions from seeds placed in
proportion to $1 + \beta s$. We found this to be a poor fit for 3D scenes, for two reasons. First, the budget sets a fixed token count and thus matches the scene's size rather than its content.
Second, uniform surfaces still receive many tokens because a fixed budget must be spent somewhere. Even with $\beta=10$, the floor alone takes 129 tokens per scan (PTv3: 184), and floors and walls comprise 41\% of all tokens (\model: 33\%; PTv3: 52\% on a sample). 
Merging avoids both problems, since a uniform region keeps merging until its content changes, so the count is determined by scene content.

\subsection{MAE}
\label{supp:sec:mae_details}

 \begin{table}[tb]
\centering
\caption{\textbf{MAE augmentations.} We apply a variety of augmentations to the scene and voxel mask grid, in order to increase the challenge of masked predictions.}
\label{tab:supp-mae-aug}
\resizebox{\linewidth}{!}{%
\begin{tabular}{llrp{1.7in}}
\toprule
Augmentation & Stage & Prob & Settings \\
\midrule
Dropout         & Scene & 20\% & drops 20\% of points \\
Rotation ($z$)    & Scene & 50\% & up to $\pm180^\circ$ \\
Rotation ($x$)    & Scene & 50\% & up to $\pm2.8^\circ$ \\
Rotation ($y$)    & Scene & 50\% & up to $\pm2.8^\circ$ \\
Scaling           & Scene & 100\% & uniform 0.9--1.1, same on all axes \\
Flip ($x$)            & Scene & 50\% & \\
Flip ($y$)            & Scene & 50\% & \\
Jitter          & Scene & 100\% & $\sigma = 5$\,mm per point, clipped to 2\,cm \\
Elastic distortion     & Scene & 95\% & two granularities \\
Chrom. auto contrast & Scene & 20\% & \\
Chrom. translation & Scene & 95\% & ratio 0.05 \\
Chrom. jitter       & Scene & 95\% & $\sigma = 0.05$ \\
Sphere crop            & Scene & 100\% & keeps 60\% of points, then caps at 200{,}000 \\
\midrule
Rotation ($z$) & Grid & 100\% & uniform 0--360$^\circ$ \\
Cell size jitter        & Grid & 100\% & 0.36--0.44\,m per scene \\
Origin offset           & Grid & 100\% & 0 to one cell per axis \\
Padding                 & Grid & 100\% & 0--2 cells per side of each axis \\
\bottomrule
\end{tabular}%
}
\end{table}

 \mypara{Masking.} During training, we randomly mask voxels $\mathcal{M}_{\mathcal{V}}\subset \mathcal{V}_{\text{mae}}$ in the scene, masking large $\SI{40}{\centi\metre}$ voxels to be comparable in size to the average \model token. We use voxels as the shape for their simplicity and compatibility with our decoder objective. 
 Furthermore, we follow \citet{he2022masked} and employ a simple random strategy rather than neighbourhood masking. Because the voxel position and size are independent of the tokens, neighbourhood masking is effectively equivalent to using a large voxel size.
 Following masking, we tokenize the remaining visible scene into tokens $T$.

 \mypara{Augmentations.} As in tokenization, we subsample points within a $\SI{2}{\centi\metre}$ voxel grid. We further augment the raw scene, following Volt~\citep{yilmaz2026volt}, as well as the voxel masking grid. The complete set of augmentations is described in \cref{tab:supp-mae-aug}. Grid augmentations in particular prevent the model from using shortcuts based on the masked voxel alignment to the scene (\eg assuming that the outermost voxels always contain points).

 \mypara{Patch embedding.} Because \model tokens compress much more of the scene into the same representation, we apply a deeper patch embedding method to ensure that the important information is represented early in the encoder.
 Within each token $t\in T$, we first voxelize the scene into $\SI{2}{\centi\metre}$ voxels, averaging the colour and normal features per voxel for points within the token. We construct the input embedding per voxel as
 \begin{equation}
     \mathbf{e}_v = W_{\text{emb}}([\mathbf{c}_v; \mathbf{n}_v; \log(t_{\text{dim}})]) + p_{\text{fourier}}(\mathbf{v}_{\text{cent}} - \mathbf{t}_{\text{cent}}),
 \end{equation}
 where $W_{\text{emb}}$ comprises a projection layer and $t_{\text{dim}}$ is the axis-aligned dimensions of the token.
  We then run attention on 256-length windows of the voxels of each token, ordered by a Morton curve. The windowed attention is implemented through two Volt~\citep{yilmaz2026volt} blocks. We shift the windows between the two blocks to ensure information can be passed between chunks.
  We further incorporate RoPE based on the voxel integer coordinates into each attention layer. We use a final attention layer to pool the representations of each voxel into a single 512-dim vector for the token, which is then mapped to a 768-dim $\mathbf{e}_t$.
  The patch embedding module contains 0.5M parameters, so the impact on the compute is relatively small.

 \mypara{Encoder.}
 The encoder uses the Volt-B~\citep{yilmaz2026volt} architecture, which employs a vanilla transformer to encode the adaptive tokens. We use this architecture to minimize any skip connections or leakage from intra-token information, demonstrating only the potential of the tokens themselves.

 \mypara{Decoder.}
 The MAE decoder is implemented as 4 Volt blocks, which is given projected visible-token embeddings from the encoder and mask tokens at each masked position. The mask token positions are encoded via RoPE~\citep{yilmaz2026volt}. After a final layer normalization, the decoder outputs a prediction for each masked token consisting of the occupancy, colour, and normal of each cell (\emph{subvoxel}) in an $8^3$ sub-grid $\mathcal{U}_v$ within the masked voxel $v \in \mathcal{M}_{\mathcal{V}}$. 
 The occupancy for subvoxel $u \in \mathcal{U}_v$ is predicted as a scalar score $\hat{s}_u$ corresponding to a truncated distance $\hat{d}_u = 0.5 - \hat{s}_u$ between centers to the nearest occupied subvoxel. Thus $s_u=0.5$ corresponds to an occupied subvoxel, and lower $s_u$ correspond to a larger predicted distance (capped at $\tau_{\text{occ}} = 3$, or three sub-voxels). We find that using a thresholded unsigned distance over a binary occupancy provides more loss signal that improves downstream performance slightly.
 The colour $\hat{\mathbf{c}}_u$ is predicted as the mean RGB channels, normalized to $[0, 1]$.
 Finally, the normal $\hat{\mathbf{n}}_u$ is predicted as a vector, corresponding to the direction of the mean normal in the sub-voxel.

 \mypara{Loss objective.}
 We define the loss $\mathcal{L}$ as the combination of the occupancy, colour, and normal losses. Defining $\mathcal{U} = \bigcup_{v \in \mathcal{M}_{\mathcal{V}}} \mathcal{U}_v$, 
 the occupancy loss $\mathcal{L}_{\text{occ}}$ is given as the L1 loss
 \begin{align}
     \mathcal{L}_{\text{occ}} &= \frac{1}{|\mathcal{U}|}\sum_{u\in \mathcal{U}} l_{\text{occ}}(u) \\
     l_{\text{occ}}(u) &= \frac{1}{\tau_{\text{occ}}} \begin{cases} |\hat d_u - d_u| & d_u < \tau_{\text{occ}} \\
        \max(0,\ \tau_{\text{occ}} - \hat d_u) & d_u = \tau_{\text{occ}}
     \end{cases}
 \end{align}
 We define the colour loss $\mathcal{L}_{\text{col}}$ with respect to $l_{\text{col}}(u)$ using the L2 loss:
 \begin{equation}
     l_{\text{col}}(u) = \big\|\hat{\mathbf{c}}_u - \mathbf{c}_u\big\|_2^2.
 \end{equation}
 Lastly, the normal loss $\mathcal{L}_{\text{norm}}$ is the average over $l_{\text{norm}}(u)$ using the cosine similarity:
 \begin{equation}
     l_{\text{norm}}(u) = 1 - \frac{\hat{\mathbf{n}}_u^{\top}\mathbf{n}_u}{\|\hat{\mathbf{n}}_u\|\,\|\mathbf{n}_u\|}.
 \end{equation}
 We combine the losses as
 \begin{equation}
     \mathcal{L} = \mathcal{L}_{\text{occ}} + \lambda_{c} \mathcal{L}_{\text{col}} + \lambda_{n}\mathcal{L}_{\text{norm}},
 \end{equation}
 where we set $\lambda_{c}=\lambda_{n}=1$ for our experiments.

\subsection{Task Heads}
\label{supp:sec:task_heads}

 \mypara{Segmentation.} 
 As seen in \cref{tab:main}, the purity of \model tokens is slightly lower than using many small tokens, as in voxel methods. Furthermore, \model tokens are large, making decoding into constituent labels more difficult. 
 We implement the segmentation head by first projecting token features onto \emph{fragments} of each token, determined by dividing each token into a grid with cell size $\SI{10}{\centi\metre}$. 
 We construct the fragment embedding by encoding its constituent point colours, normals, and relative positions through an MLP. We aggregate the mean and max, along with the log point count, and map them to a 256-dimensional vector. We then combine this with the token embedding and Fourier position embedding of the token to create the fragment embedding.
 We then use two Volt blocks with windowed attention to decode the fragment embeddings, similar to the patch embedding module, and combine the resulting fragment features with each point's projected features. A final MLP is used to predict the per-point features, which are mapped to the segmentation classes.

 \mypara{Text-conditioned tasks.} 
 For all text-conditioned tasks, we feed the embedded tokens to a 2D VLM in sequence with the text query. Although the tokens are not aligned, we can still leverage the text and visual understanding in downstream tasks. We use the Omni Superpoint Transformer (OST) based on \citet{deng20253dllava} as a connector to map the token embeddings to a representation compatible with the VLM.
 To train the VLM, we use LoRA with $r=32$ and $\alpha=64$.

 \mypara{Visual grounding.} 
 To output a grounding prediction, we fine-tune the model with a learned \texttt{[SEG]} token. The learned embedding is then fed through the OST to attend to the scene tokens, outputting a logit per scene tokens to predict which correspond to the target object(s).

 \mypara{Question answering.} 
 We apply a cross-entropy loss over the VLM text output to train the QA output. During inference, we apply beam search with 5 beams.

 \mypara{Captioning.} 
 To specify the object, we average the token features and centroids corresponding to the object query. The loss and inference are performed similarly to QA.

\subsection{Implementation Details}
\label{supp:sec:implementation_details}

\mypara{Surprise model.}
$g_\theta$ is a sparse 3D U-Net with 3.25M parameters. We mask balls of radius $r=\SI{10}{\centi\metre}$ until $\tau_{\text{ball}} = 30\%$ of the points are hidden and train for 20 epochs with batch size of 8, AdamW~\citep{loshchilov2017adamw} (learning rate $2\times10^{-3}$, weight decay 0.05), and a one-cycle learning rate scheduler.

\mypara{Tokenization.}
During inference, we run masked passes until every voxel has been masked twice and averaged its predictions. We use $K = 16$ neighbours, $\tau_{\text{low}} = 0.1$, $\tau_{\text{high}} = 0.5$, and $c = 0.5$, and merge tokens with fewer than $m=10$ points into their most similar neighbour. The tokenizer stays frozen afterwards.

\mypara{MAE pretraining.}
During MAE training, we mask 40\% of the scene with $\SI{40}{\centi\metre}$ voxels. 
We pretrain for 400 epochs on ScanNet~\citep{dai2017scannet},
ScanNet++~\citep{yeshwanth2023scannetpp}, ARKitScenes~\citep{dehghan2021arkitscenes}, and S3DIS~\citep{armeni2016s3dis} (areas 1-4 and 6) with batch size 16, AdamW (learning rate $5\times10^{-4}$, weight decay 0.05), a one-cycle scheduler, and an EMA of the weights with decay 0.999. 
We train on 4 L40S GPUs for around 3.3 days.

\begin{table}[t]
    \centering
    \caption{\textbf{Volt~\citep{yilmaz2026volt} vs. \model on VG and QA.} 
    We extend Volt to integrate with Qwen2.5-VL-7B~\citep{bai2025qwen25vl} to determine whether a simple baseline, with a similar model size and training scheme to \model, yields better downstream performance than \model with Qwen2.5-VL-7B. 
    We measure accuracy at IoU 0.25 and 0.50 on
    ScanRefer~\citep{chen2020scanrefer}, CIDEr on ScanQA~\citep{azuma2022scanqa} and exact match on
    SQA3D~\citep{ma2022sqa3d}, with the GFLOPs and peak memory (GiB) of one query. 
    \model beats Volt on all metrics using fewer GFLOPs and less memory, showing the benefits of adaptive tokens and masked training and that simply extending supervised Volt training to a VLM does not yield better performance on complex tasks.}
    \label{tab:supp-results-volt-vg-qa}
    \resizebox{\linewidth}{!}{
    \begin{tabular}{l rr rr r r}
    \toprule
        & & & \multicolumn{2}{c}{ScanRefer} & ScanQA & SQA3D \\
        \cmidrule(lr){4-5}
        & GFLOPs$\downarrow$ & Mem$\downarrow$ & @0.25 & @0.50 & C & EM \\
    \midrule
        Volt~\citep{yilmaz2026volt} & 25.8k & 18.0 & 58.7 & 47.3 & 82.0 & 54.6 \\
    \midrule
        \textbf{\model} & 16.8k & 16.8 & 62.2 & 50.1 & 88.6 & 55.1 \\
    \bottomrule
    \end{tabular}
}
\end{table}
\begin{table*}[t]
    \centering
    \caption{\textbf{Additional downstream tasks.} Accuracy at IoU 0.25 and 0.50 on
    Nr3D~\citep{achlioptas2020referit3d}, F1 at IoU 0.25 and 0.50 on Multi3DRefer~\citep{zhang2023multi3drefer}, and CIDEr (C) and BLEU-4 (B-4) on Scan2Cap~\citep{chen2021scan2cap}, with the GFLOPs and peak memory (GiB) of one query. Our method beats \hltext[hlC]{3D-LLaVA}~\citep{deng20253dllava}, the closest comparison, on Multi3dRefer and Scan2Cap and achieves competitive performance compared to \hltext[hlB]{adaptive} and \hltext[hlA]{SSL} methods on many metrics, using significantly less compute. Further, \model beats existing benchmarks on Scan2Cap. For \model, the VLM's GFLOPs are in brackets. We omit additional results for LEO-VL~\citep{huang2025leovl} as the code is not currently available.}
    \label{tab:supp-results-vg-cap}
    {
    \begin{tabular}{l rr rr rr rr}
    \toprule
        & & & \multicolumn{2}{c}{Nr3D} & \multicolumn{2}{c}{Multi3DRefer} & \multicolumn{2}{c}{Scan2Cap} \\
        \cmidrule(lr){4-5} \cmidrule(lr){6-7} \cmidrule(lr){8-9}
        & GFLOPs$\downarrow$ & Mem$\downarrow$ & A@0.25 & A@0.50 & F1@0.25 & F1@0.50 & C & B-4 \\
    \midrule
        Video-3D LLM~\citep{zheng2025video3dllm} & 135k & 21.2 & - & - & 58.0 & 52.7 & 83.8 & 41.3 \\
        \hlrow[hlC] 3D-LLaVA~\citep{deng20253dllava} & 2.63k & 14.97 & 51.9 & 44.0 & 45.5 & 34.9 & 78.8 & 36.9 \\
        LLaVA-3D~\citep{zhu2025llava3d} & 29.3k & 15.1 & - & - & 49.8$^\dagger$ & 43.6$^\dagger$ & 84.1 & 42.6 \\
        Qwen-3D~\citep{lin2026qwen} & 318k & 8.2 & 58.0 & 49.1 & - & - & - & - \\
        Volt~\citep{yilmaz2026volt} + Qwen2.5 & 25.8k & 18.0 & 51.3 & 38.1 & 53.6 & 44.2 & 90.9 & 38.6 \\
    \midrule
        \hlrow[hlB] Efficient3D~\citep{lin2026efficient3d} & 228k & 12.7 & - & - & 58.5 & 53.9 & 75.4 & 35.5 \\
        \hlrow[hlB] LEO-VL~\citep{huang2025leovl} & - & - & - & - & - & - & 77.3 & 43.8 \\
    \midrule
        \hlrow[hlA] Locate-3D~\citep{arnaud2025locate3d} & 2.15M & 10.8 & 53.7 & 40.5 & - & - & - & - \\
    \midrule
        \textbf{\model (LLaVA-1.5)} & 583 (+16.4k) & 1.60 (+13.6) & 39.1 & 27.3 & 49.4 & 40.2 & 92.3 & 39.3 \\
        \textbf{\model (Qwen2.5)} & 570 (+16.3k) & 1.60 (+15.2) & 54.2 & 41.1 & 56.0 & 46.1 & 91.3 & 39.4 \\
    \bottomrule
    \end{tabular}
}
        \par\vspace{2pt}
    {\footnotesize\raggedright $^\dagger$LLaVA-3D reports accuracy at 0.25 and 0.50 IoU in their paper but has not released code/weights to compute the F1.\par}
\end{table*}

\mypara{Segmentation.}
We train for 200 epochs on the same datasets. We use similar settings to MAE training but with a 500-step warmup in which the encoder is frozen, a learning rate of $10^{-3}$, and a layer decay of 0.75 to ensure that the encoder does not deviate too far from the MAE trained weights. To match Volt~\citep{yilmaz2026volt}, we also train with teacher distillation, though we find that this only helps with stability rather than improving performance, as well as label smoothing and Mix3D~\citep{nekrasov2021mix3d}. We train on 4 L40S GPUs for around 2.5 days.

\mypara{Text-conditioned tasks.}
We finetune \model with the VLM for 8 epochs. We adjust the settings from MAE to use a learning rate of $10^{-4}$ with warmup over the first 5\% of training. The encoder is frozen during training. We train on 4 RTX PRO 6000 GPUs for 12 hours.

\begin{figure*}[t]
\centering
\includegraphics[width=\linewidth]{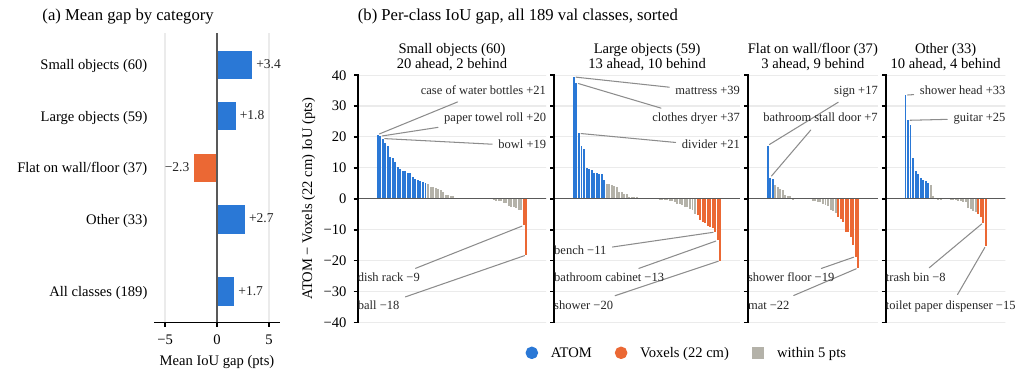}
\caption{\textbf{Per-class IoU comparison.} We evaluate the difference in per-class IoU between \model and voxelization using a similar token count ($\SI{22}{\centi\metre}$). We find that \model improves on standard voxels in nearly all groups of classes except flat objects on walls and floors.
} 
\label{fig:supp-experiments-per-class-iou}
\end{figure*}

\begin{figure*}[t]
  \centering
  \includegraphics[width=\textwidth]{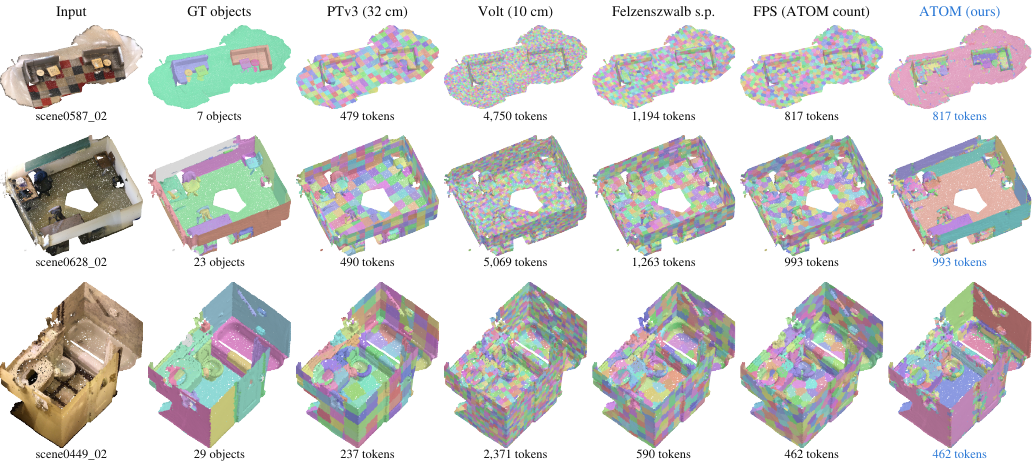}
  \caption{\textbf{Comparison with other tokenizers} on three held-out ScanNet scans. Token colours are random; each panel
  gives its token count. Ours uses $c{=}0.5$, $m{=}10$, the setting of our main model, and FPS uses the same number of
  tokens per scan. Ours covers floors and walls with a few large tokens and spends its tokens on objects.}
  \label{fig:qual_comparison}
\end{figure*}

\begin{figure*}[t]
  \centering
  \includegraphics[width=\textwidth]{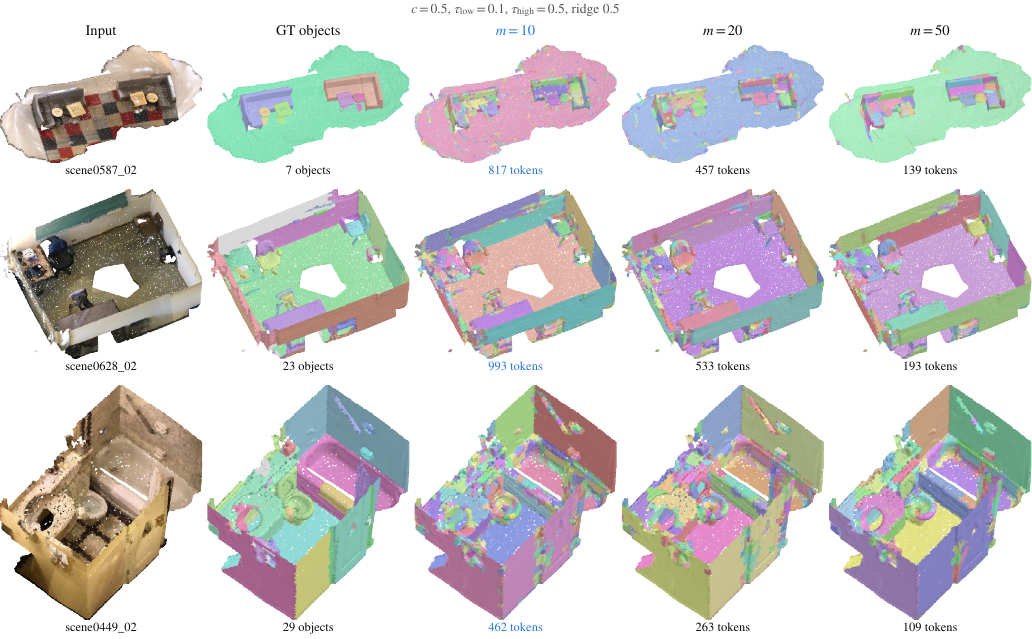}
  \caption{\textbf{Effect of the minimum token size} $m$, with all other settings fixed ($c{=}0.5$,
  $\tau_\text{low}{=}0.1$, $\tau_\text{high}{=}0.5$). Raising $m$ from 10 to 50 reduces the token count by 4--6$\times$
  (\eg 817 to 139 tokens on the first scan) while large surfaces keep the same few tokens.}
  \label{fig:qual_min_size}
\end{figure*}
 
\section{Additional Experiments}
\label{supp:sec:additional_experiments}

 We run additional experiments on downstream tasks (\cref{supp:sec:expr_downstream_tasks}) to demonstrate the efficiency of our method. 
 We also conduct analysis of the tokenizer (\cref{supp:sec:expr_tokenizer}) and the masked modeling (\cref{supp:sec:expr_masked_modeling}) to study the impact of different design choices.

\subsection{Downstream Tasks}
\label{supp:sec:expr_downstream_tasks}

 \mypara{Comparison with Volt.} We compare \model to Volt~\citep{yilmaz2026volt} used as a frozen encoder for Qwen2.5-VL-7B~\citep{bai2025qwen25vl}. We fine-tune the VLM on visual grounding and question answering, trained identically to \model but using the released indoor segmentation weights. 
 We show the results on the main benchmarks in \cref{tab:supp-results-volt-vg-qa} and additional benchmarks in \cref{tab:supp-results-vg-cap}. \model surpasses Volt in every benchmark, showing the benefits of adaptive tokens and MAE training and that the Volt architecture cannot simply be integrated with a VLM to achieve strong downstream performance. 
 Furthermore, Volt with a VLM requires significantly more compute to train. In order to fit the model on our GPUs, we had to use the OST to select the most relevant 1536 voxel tokens (approximately the number used by \model).

 \mypara{Additional benchmarks and tasks.} We additionally evaluate \model on Nr3D~\citep{achlioptas2020referit3d} and Multi3DRefer~\citep{zhang2023multi3drefer} for visual grounding and Scan2Cap~\citep{chen2021scan2cap} for captioning (\cref{tab:supp-results-vg-cap}). We find that \model achieves a higher CIDEr score on Scan2Cap against prior methods and competitive performance on additional visual grounding benchmarks, notably beating Locate-3D~\citep{arnaud2025locate3d} on Nr3D and its closest comparison, 3D-LLaVA~\citep{deng20253dllava}, on Multi3DRefer. We use fewer GFLOPS than nearly all existing works.

 \mypara{Segmentation analysis.} We find that the lowest performing classes tend to be 1) objects (\eg picture frames, doors) that are close to walls or other structural elements; 2) fine-grained classes that have similar parent categories (\eg dining table and table); 3) small-object classes, especially those that are flat against a larger surface (\eg plate on table); and 4) rare classes.
 We compare per-class mIoU between \model and voxelization with a similar token count in \cref{fig:supp-experiments-per-class-iou}. \model achieves higher mIoU in all categories except flat objects on walls, which have similar normals to their adjacent surfaces and are harder to separate using the surprise model.

\begin{table}[t]
  \centering
  \caption{\textbf{Tokenizer without the surprise model.} We replace the predictive change ($\mathrm{pc}$) with the raw colour
  change between neighbours ($\mathrm{cc}$) and keep the normal variation ($\mathrm{nv}$) and merging unchanged. We compare the two variations with token counts matched
  within 10\% on ScanNet and ScanNet++ test scenes.  
  At similar token counts, our tokenizer with the surprise model has higher purity,  better recall for small objects (SR), and better boundary recovery (BR, BP).}
    \setlength{\tabcolsep}{4pt}
    \resizebox{\linewidth}{!}{
    \begin{tabular}{@{}llrcccc@{}}
    \toprule
    Setting & Score & Tokens & Purity & SR & BR & BP \\
    \midrule
    \multirow{2}{*}{$c{=}0.5$, $m{=}10$}
      & $pc + nv$ (ours) & 1{,}236 & \textbf{94.0} & \textbf{99.0} & \textbf{89.9} & \textbf{18.1} \\
      & $cc + nv$        & 1{,}201 & 85.4 & 90.2 & 82.3 & 16.6 \\
    \midrule
    \multirow{2}{*}{$c{=}1$, $m{=}20$}
      & $pc + nv$ (ours) & 575 & \textbf{93.4} & \textbf{96.5} & \textbf{82.8} & \textbf{19.7} \\
      & $cc + nv$        & 568 & 81.7 & 89.0 & 79.3 & 16.3 \\
    \midrule
    \multirow{2}{*}{$c{=}1$, $m{=}50$}
      & $pc + nv$ (ours) & 265 & \textbf{92.7} & \textbf{90.8} & \textbf{71.9} & \textbf{23.2} \\
      & $cc + nv$        & 265 & 80.2 & 87.3 & 66.5 & 15.9 \\
    \bottomrule
  \end{tabular}
  }
  \label{tab:color_ablation}
  \end{table}
\begin{figure}
  \centering
  \includegraphics[width=\linewidth]{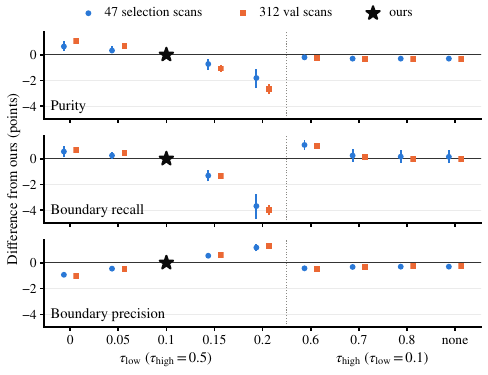}
  \caption{\textbf{Trade-offs of the hysteresis thresholds.} Difference from our thresholds ($\star$) at the same token count
  ($m{=}20$, interpolated over $c$), with 95\% paired bootstrap intervals over scans. Every alternative is worse than ours
  in at least one metric on both splits, and none gains more than 1.4 points in any metric. $\tau_\text{low} \geq 0.3$ and
  $\tau_\text{high} \leq 0.4$ do not reach this token count on the tested values of $c$ and are not shown.}
  \label{fig:threshold_tradeoff}
\end{figure}

\begin{figure}[t]
\centering
\includegraphics[width=\linewidth]{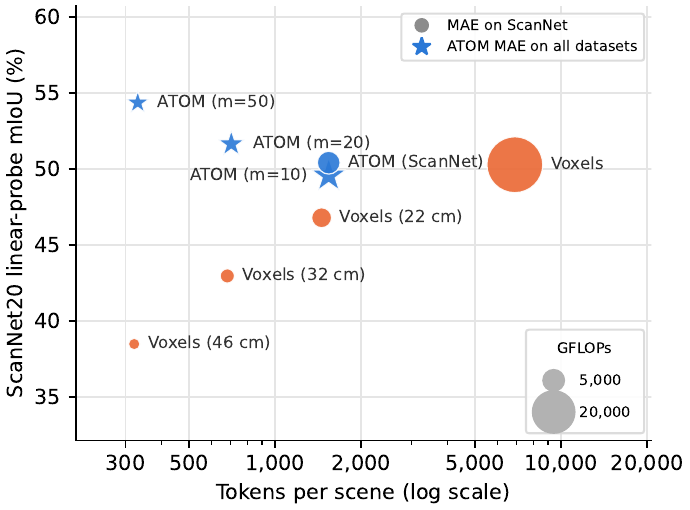}
\caption{\textbf{ATOM vs voxelization at different sizes.} We compare linear probe mIoU on ScanNet20 between \model and voxelization at different voxel sizes, all trained on MAE. We find that larger voxels have more semantic variability within each token and thus decreased linear probe performance, whereas larger \model tokens contain more semantic information, suggesting better semantic coherence within \model tokens.}
\label{fig:supp-experiments-tokenizer-ablation}
\end{figure} \begin{figure}[t]
\centering
\includegraphics[width=0.5\textwidth]{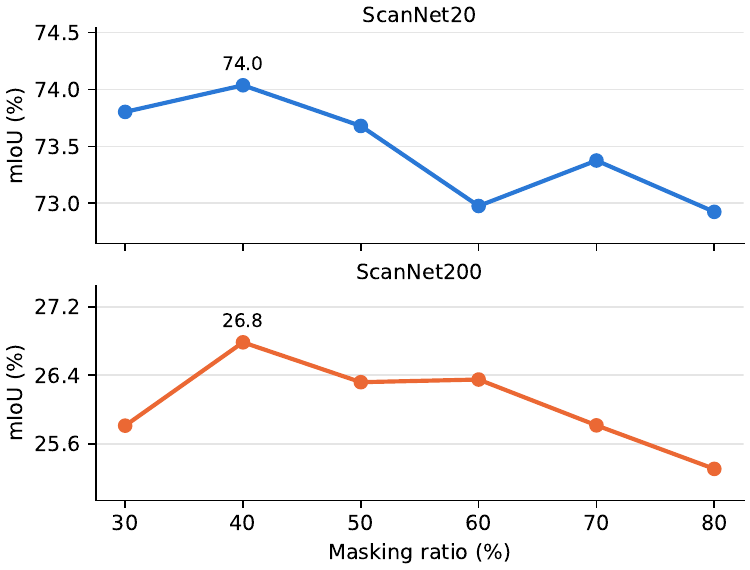}
\caption{\textbf{MAE masked ratio.} We evaluate the best choice of mask ratio for \model using the downstream mIoU on ScanNet20 and ScanNet200. We find that masking 40\% of voxels gives the best downstream performance.}
\label{fig:main-experiments-masked-ratio}
\end{figure}
 
\begin{table}[t]
    \centering
    \caption{\textbf{Token distribution study.} We compare \model to token masking with token decoding and voxel decoding using linear probe mIoU on ScanNet20 and ScanNet200. We find that \model achieves comparable performance to the best alternate strategy, supporting that masking before tokenizing does not significantly impact the performance of \model as a result of training on a different token distribution.}
    \label{tab:supp-results-token-distribution}
    \resizebox{\linewidth}{!}{
    \begin{tabular}{l rr}
    \toprule
        method & ScanNet20 & ScanNet200 \\
    \midrule
        Token mask & 45.4 & 11.8 \\
        Token mask, voxel decode & 50.0 & \textbf{14.6} \\
        \textbf{Voxel mask (ours)} & \textbf{50.4} & 14.3 \\
    \bottomrule
    \end{tabular}
}
\end{table}
 
 \begin{figure*}[t]
\centering
\includegraphics[width=\linewidth]{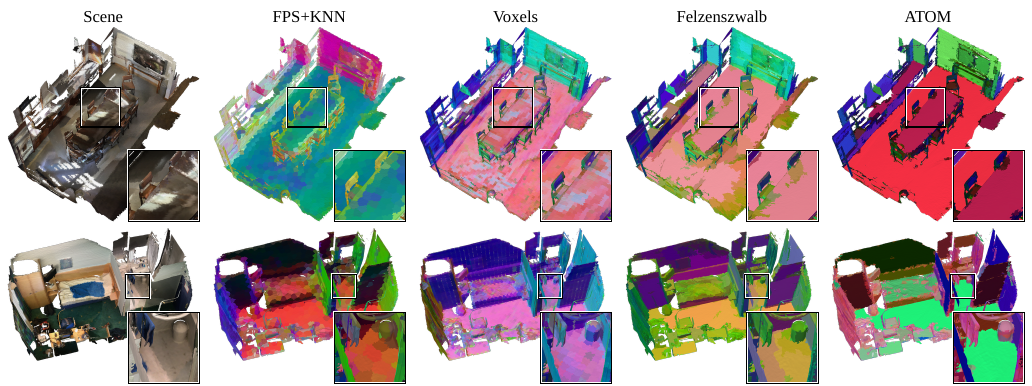}
\caption{\textbf{PCA comparison of MAE features.} 
We visualize the PCA features of frozen encoders on different tokenization methods (random scenes) to evaluate the coherence and variation of the dominant features.
The colours show the three primary components of each token feature in RGB. Similar colours within each method have similar features (up to the three primary components), whereas complementary colours have orthogonal features.
\model has more coherent features within objects (row 1, zoom), as shown by the lower colour variance within objects by \model compared to other tokenizers, while still capturing sub-object variance (\eg the backs vs seats of chairs). 
\model also has sharper boundaries between objects (row 2, zoom), whereas tokens from other methods that span boundaries average features of both objects.
While \model has some robustness to high lighting variance (\eg light shining on dining table), future work can further improve robustness to lighting and clean up tokens at boundaries.
}
\label{fig:supp-experiments-mae-pca}
\end{figure*}

 \begin{figure}[t]
\centering
\includegraphics[width=\linewidth]{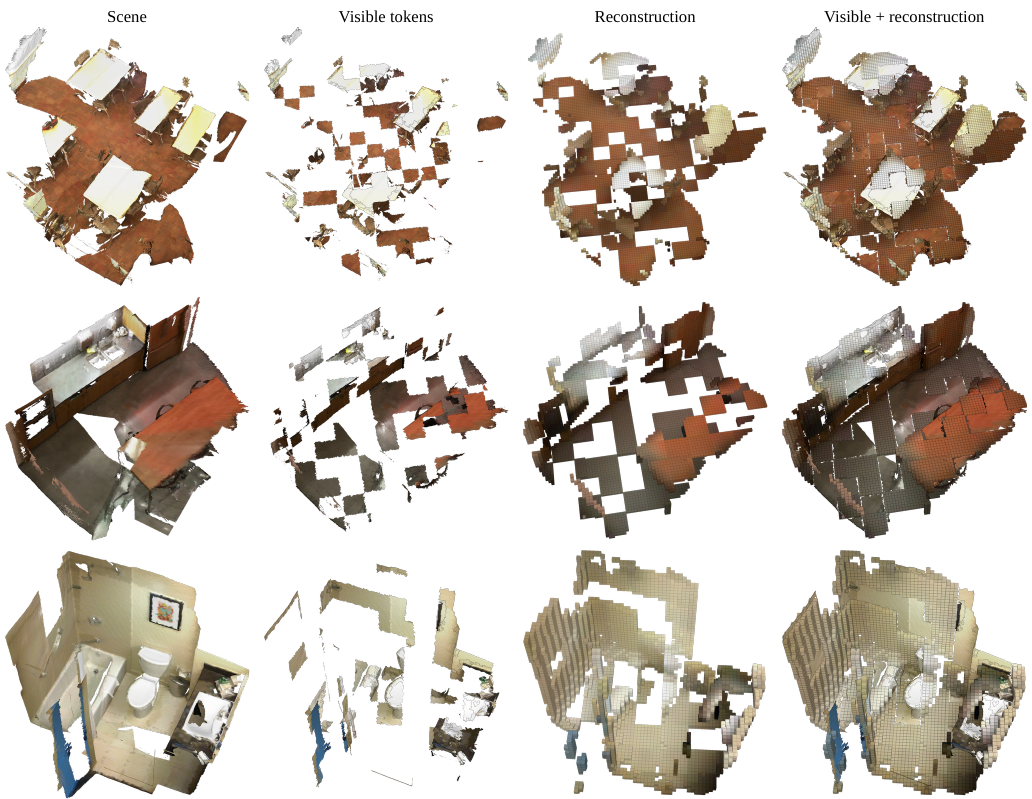}
\caption{\textbf{MAE reconstruction.} We visualize the reconstruction of three ScanNet scenes where we mask 60\% of voxels ($\SI{40}{\centi\metre}$). \model predicts the occupancy, colour, and normal of an $8^3$ sub-voxel grid for each masked voxel. We show both the visible scene after masking (column 2), the reconstructed masked voxels (column 3), and then combiend scene (column 4) for reference. Despite training only on a 40\% masking rate, we are able to produce a relatively accurate reconstruction at higher masking rates.}
\label{fig:supp-experiments-mae-reconstruction}
\end{figure}

\subsection{Tokenizer}
\label{supp:sec:expr_tokenizer}
 
 \mypara{Does Felzenszwalb~\citep{felzenszwalb2004efficient} yield better tokens than \model on new datasets?}
 Because Felzenszwalb is used to segment ScanNet~\citep{dai2017scannet} and ScanNet++~\citep{yeshwanth2023scannetpp} scenes before annotation, we further compare \model to Felzenszwalb for tokenization on only ARKitScenes~\citep{dehghan2021arkitscenes} and S3DIS~\citep{armeni2016s3dis}, which use other algorithms for oversegmentation. We find that the \model tokenizer achieves 72.5 mIoU on S3DIS, whereas Felzenszwalb achieves 73.0 mIoU, showing a considerable decrease in the gap in performance. However, Felzenszwalb uses $1.6\times$ the number of tokens across both datasets as \model for comparable performance.

 \mypara{Can raw colour changes replace the surprise model?}
 To test whether the surprise model is needed, we replace the predictive change $\mathrm{pc}(x)$ with the raw colour change $\mathrm{cc}(x) = \mathbb{E}_{y \in \mathcal{N}(x)} \lVert \mathbf{c}_x - \mathbf{c}_y \rVert_2$ over the same neighbours and combine it with $\mathrm{nv}(x)$ and merge exactly as in \model.
 As shown in \cref{tab:color_ablation}, purity drops by 8.6--12.5 points without the surprise model, including an equal token count. Boundary recall, precision, and small object recall are lower at every setting of $c$ and $m$.

 \mypara{Sensitivity to the hysteresis thresholds.}
 In \cref{fig:threshold_tradeoff}, we evaluate our default settings $\tau_{\text{low}} = 0.1,\tau_{\text{high}}=0.5$ against $\tau_\text{low} \in \{0, 0.05, 0.15, 0.2\}$ with
 $\tau_\text{high}{=}0.5$ and $\tau_\text{high} \in \{0.6, 0.7, 0.8\}$ or no cap with $\tau_\text{low}{=}0.1$. 
 For each, we select $c$ at $m=20$ to reach a comparable token count to our default settings.
 Decreasing $\tau_\text{low}$ improves purity and boundary recall at the cost of boundary precision, and increasing it does the opposite. 
 On the other hand, increasing $\tau_\text{high}$ lowers purity and precision. 
 Each of these alternatives is worse than ours in at least one metric, and none gains more than 1.4 points in any, so our thresholds are a balanced choice rather than the optimum of a single metric. 
 Higher values of $\tau_\text{low}$ (0.3, 0.4) and lower values of $\tau_\text{high}$ (0.2--0.4) produce too few tokens to reach our count for any tested $c \in [0.1, 4]$.

 \mypara{Qualitative comparison.} 
 \Cref{fig:qual_comparison} compares our tokens with those of other tokenizers on three held-out scans. Geometric tokenizer (PTv3, Volt and FPS) spread their tokens evenly over the scene, so floors and walls take most of them, while Felzenszwalb follow colour and geometry edges. Our tokens instead cover large surfaces with few tokens and follow object boundaries.
 \Cref{fig:qual_min_size} shows how the minimum size $m$ controls the scale: larger values merge the tokens on objects further, while floors and walls are already covered by a few large tokens.

\subsection{Masked Modeling}
\label{supp:sec:expr_masked_modeling}

 \mypara{Decreasing the number of tokens favors \model over voxelization.}
 We compare training voxel tokenizers with the MAE at voxel sizes that yield token counts comparable to ATOM at the tested settings ($m=\{10,20,50\}$). We show the results in \cref{fig:supp-experiments-tokenizer-ablation}. We find that the linear probe mIoU on ScanNet20 decreases as the size of the voxels increases and number of voxels decreases. We attribute this to each voxel containing more semantic variation, thus making it harder to generate rich semantic representations. 
 On the other hand, the mIoU actually increases for \model as the token count decreases, suggesting that the semantics of the tokens actually become richer and more aligned with the object classes, with negligible impact from the slight decrease in purity with larger \model tokens.

 \mypara{The ideal masking ratio for \model is near 40\%.}
 We experiment with different masking ratios for the MAE and show the results with fine-tuning in \cref{fig:main-experiments-masked-ratio}. We find that masking 40\% of voxels yields the best downstream performance for segmentation. Although most other visual modalities use high masking ratios~\citep{he2022masked, feichtenhofer2022masked}, we find that a low ratio works because \model tokens are large, thus there are fewer bits of encoded information that the model can use to decode the masked voxels compared to a finer tokenization of the scene.

 \mypara{No drop in performance due to tokenizing after masking.}
 We tokenize the scene after masking so that the tokens do not implicitly encode the contents of the masked voxels. However, these tokens have a different shape and size distribution than tokens during downstream tasks, since masked voxels remove points that otherwise would have been part of the surrounding token. 
 In \cref{tab:supp-results-token-distribution}, we extend the study of \cref{fig:main-experiments-pos-leakage} and also evaluate an alternative implementation in which we mask whole tokens but decode voxels centered at the masked tokens. These strategies both preserve the original adaptive tokens during MAE training. We find that \model performs comparably to or better than the ablated token masking strategies, demonstrating that there is no loss in performance due to training the encoder on a different token distribution. 

 \mypara{\model has more cohesive encoded features within each object and object part.}
 We visualize the PCA features in \cref{fig:supp-experiments-mae-pca} on the encoded features produced by the MAE for several different tokenizers. While the MAE method overall demonstrates strong feature learning, FPS and voxelization both have tessellation artifacts matching the boundaries of their tokens on surfaces with low semantic variance. While Felzenszwalb improves on them, its tokens still break the floor and other uniform regions into patches. \model, through content-adaptive tokens, exhibits the most coherent semantic features, aligned to object boundaries. We also see variation within objects aligned with object parts, suggesting that the tokens retain sub-object feature variance.

 \mypara{\model can create coarse scene reconstructions based on partial scene information.} 
 Without further training after the MAE objective, we visualize using \model to reconstruct a scene after masking voxels. in \cref{fig:supp-experiments-mae-reconstruction}, we see that \model can reconstruct masked voxels at higher masking rates than seen during training, with reconstructed voxels following the original scene content well. Errors occur mainly at finer details that cannot be known from the visible tokens. Although the reconstructed voxels are only at sub-voxel resolution ($\SI{5}{\centi\metre}$), future work can explore using this model for finer point cloud scene reconstruction.

\section{Discussion}
\label{supp:sec:discussion}

  \begin{figure}[t]
\centering
\includegraphics[width=\linewidth]{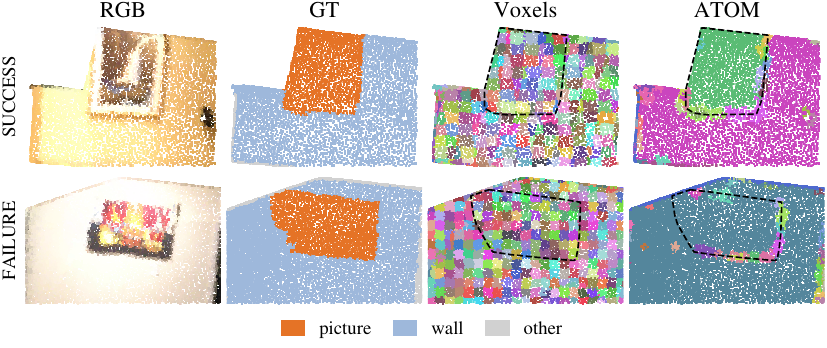}
\caption{\textbf{Picture frame failure case.} Picture frames are particularly challenging to tokenize separately from the wall due to their parallel normals. We show one case (row 1) where \model is able to tokenize the picture frame separately and a second (row 2) where the picture frame is merged with the wall. While other tokenizers such as voxels incidentally dedicate tokens to the picture frame, they do not capture the boundary clearly either, so future work will need to improve tokenization of these cases.}
\label{fig:supp-discussion-picture-frame}
\end{figure}

  \mypara{Masking ratios may be dependent on the tokenization and masking strategies.}
  \citet{feichtenhofer2022masked} claims that the optimal masking ratio is ``related to the information redundancy of the data''. We find that the difference between the optimal ratio (60\%) found by \citet{pang2023masked} and our optimal masking ratio suggests that the masking ratio is further dependent on masking strategy and not solely determined by information redundancy. Given that our voxel size is effectively equivalent to block masking, this may strengthen previous results that lower masking ratios are acceptable when the masking region is large.

  \mypara{Independent voxel masking enables the encoder to perform empty space queries.} 
  While most tokenizers and encoders only encode the tokens themselves, our MAE trains the encoder to predict the occupancy of voxels while only needing a sparse representation. 
  Future work can explore whether the model can answer queries about empty regions in the scene (\eg determining where a vase can be placed).

  \mypara{Textural boundaries are still difficult to distinguish.}
  We found that the tokenizer had particularly more trouble distinguishing between picture frames and walls during tokenization and downstream segmentation. Because picture frames have thin width, especially in a low resolution mesh, the normals at the boundary are similar between the frame and the wall. We illustrate a failure case in \cref{fig:supp-discussion-picture-frame}. Future work can further improve aligning tokenization with the boundaries of these challenging cases.

  \mypara{Large tokens are harder to decode.} 
  Even with semantically coherent tokens, large tokens are harder to decode into their raw or semantic features because they contain a larger number of points and variable shape. Thus, they require a deeper decoder to reconstruct features. 
  Exploration suggests that this limitation comes from the lack of cross-attention across semantic boundaries between smaller units to identify the most salient features rather than a limitation of the patch embedding representation.
  While other works have shown high token reduction rates are possible, these are often based on encoders that generate large numbers of tokens already or merge tokens further downstream after information has already been extracted from them. While these can achieve better performance, they cost higher processing at the native resolution.
  Further investigation into learning better representations for adaptive tokens, especially within the semantic space rather than the point cloud space, may lead to greater performance improvements. Better alignment with existing language models can also improve grounding with the representations.

\end{document}